# Development of a Low-Cost 3D-Printed Four-Degree-of-Freedom Delta Robot as a Multidisciplinary Engineering Education Platform

Zhen Gao*, Wenbo Wang, Tom Wanyama*, Ishwar Singh

W Booth School of Engineering Practice and Technology, Faculty of Engineering, McMaster University, Hamilton, ON, Canada

* Corresponding authors: gaozhen@mcmaster.ca (Zhen Gao); wanyama@mcmaster.ca (Tom Wanyama)

Abstract: This paper presents the design, fabrication, control, and experimental evaluation of a low-cost four-degree-of-freedom (4-DOF) 3D-printed delta robot, with particular emphasis on its potential as a multidisciplinary engineering teaching platform. The robot combines additively manufactured mechanical components, stepper motors with encoder feedback, a Raspberry Pi, a programmable motor driver, and camera-based object detection to perform pick–rotate–place operations. Forward and inverse kinematics, workspace constraints, feedforward–feedback control, camera calibration, and vision-guided manipulation are developed and experimentally investigated. Beyond the technical demonstration, the paper proposes a scaffolded learning framework in which students can participate in mechanical design, additive manufacturing, assembly, motion modelling, control programming, computer vision, and system integration. The reported manufacturing cost of approximately $800–$1,000 suggests a potentially accessible alternative to commercial robotic training equipment, although the cost basis and reproducibility require further documentation. The experimental results validate aspects of the robot’s technical performance; classroom implementation and learning-outcome evaluation are identified as future work.

---

## 1. Introduction

With the further development of the modern industry, goods sorting and packing workload has intensely increased, leading to substantial labor costs. In this case, the automatic robot system is introduced to reduce costs as well as improving working efficiency and stability [1,2]. The commonly used industrial robots for picking-and-placing operations are delta robots, a kind of parallel robot firstly designed by Clavel [3]. This robot is constructed by three parallelogram arms which restrict the movement of the end platform to pure translation along the X, Y and Z direction. The universal joints attached with three arms will keep the moving platform parallel to the base, which is designed to be horizontal. The delta robot has the characteristics of high speed, high acceleration, high flexibility, and is suitable for fast sorting with small workpieces [4,5].

However, the classic delta robot's three translational degree-of-freedoms (DOFs) may not always meet the real industrial needs. Since sometimes, the packing and sorting operations require four DOFs motion with a rotating DOF around the vertical axis. According to recent research, three kinds of robot can be used to perform such rotational movements without influencing the speed and acceleration. The first one is the SCARA (Selective Compliance Assembly Robot Arm) type robot firstly proposed by Sankyo Seiki [6]. This robot uses a serial R-R-R-P sub-chain with four parallel arms (where R represents revolute joint and P represents prismatic joint) to make it rigid in the Z-axis and pliable in the X-Y plane, realizing fast sorting performance with simple chain-type kinematics. The second robot structure is designed based on the classic delta robot. It has a fourth R-U-P-U-R telescopic leg (where U represents universal joint) between the delta basement and moving platform. The end of this fourth leg is attached with a fourth actuator through the bar-linked spherical joints to rotate the end moving platform [7]. The third design is the H4, I4L and I4R family that adds embedding joints to the traveling plate [8]. In H4, the moving platform is designed as a three-body system with two R-type joints. The traveling plate, in I4L, is a four-body system with a P-R-P joint, while in I4R, is a three-body system with a P-R joint.

Even though these existing 4-DOF structures can achieve rotational movement, their drawbacks are limiting their further industrial applications. Firstly, the SCARA robot’s limit motion along Z-axis makes it inapplicable for rising or inserting operations. Its circular working area around the robot basement is not suitable for most industrial sorting lines. Secondly, attaching a new leg between the delta robot’s basement and moving platform will lag the dynamic response, introduce complex 4-DOF kinematics. The rotating structure will also introduce mechanical abrasion, decreasing the service lifetime of the system. Thirdly, the embedded joints on the moving platform will increase the moving inertial, decrease the dynamic motion speed, leading to complex kinematics and control method. The joint-based mechanical structure will also introduce large abrasion and angle error.

Except for the above limitations, most of the existing delta robots are costly, over-integrated, and hard to produce or maintain. On average, the price for a 3-DOF delta robot with an 1m*1m platform is over 6,000 dollars, and the price for a 4-DOF delta robot reaches 10,000 dollars. Apart from that, in order to realize user-friendliness, existing control systems of the delta robot are integrated designed, which limits their potential application in the research and education field [9]. The integrated system and structure also make the robot inconvenient for producing, debugging and maintaining.

In order to make the 4-DOF delta robot much simpler and open-sourced, more controllable and programmable, as well as reducing the manufacturing cost, a 3D-printed programmable delta robot with a rotating end sucker is developed. The main moving parts of the delta robot, including the universal joints, parallelogram arms and moving platform, are all made of light 3D printing materials, which enables faster dynamic response. With the benefit of this light-weight body, an extra step motor can be considered to connect with the platform to rotate the end effector. In this paper, the structure of the proposed 4-DOF delta robot will be firstly introduced in detail, including its motion range analysis based on the forward and inverse kinematics. Secondly, a self-designed motor driver named “Slush Engine” will be deployed to construct the whole programmable control system, as well as realizing the step motors’ simultaneously control. The open-sourced functions will be listed and the position feedback control method will be introduced based on these functions in detail. After this, a vision servo system, which integrates the dynamic control part, image processing, as well as error detection and calibration, is developed to realize the vision-based picking-rotating-placing operations. In the end, experiments are conducted to validate the system performance, including the operation range, sorting period, and location error.

### *1.1 Educational motivation and contribution*

Unlike a sealed commercial robot used primarily for programming exercises, the proposed platform exposes the complete engineering process to learners. Its 3D-printed arms, joints, and moving platform can be examined, modified, fabricated, and replaced; its programmable controller and Python-based control interface provide opportunities to explore the relationship between mechanical design, kinematics, feedback control, and vision-based automation. The educational contribution proposed here is therefore not merely the low acquisition cost, but the use of robot construction and integration as a sequence of authentic engineering learning activities.

This paper makes two distinct contributions: (i) a technically evaluated, low-cost 4-DOF delta-robot prototype for vision-guided manipulation; and (ii) a proposed instructional framework that maps its design and operation to practical learning tasks across mechanical engineering, manufacturing, automation, controls, programming, and computer vision. The first contribution is supported by the experiments reported below; the second requires future classroom validation.

## 2. Structure of the Proposed 4-DOF Delta Robot

This 4-DOF delta robot is mainly constructed by four parts as shown in Figure 1: static basement with three step motors fixed on it, 3D-printed parallelogram arms with universal joints, 3D-printed moving platform, and the rotating end sucker connected with a light step motor.

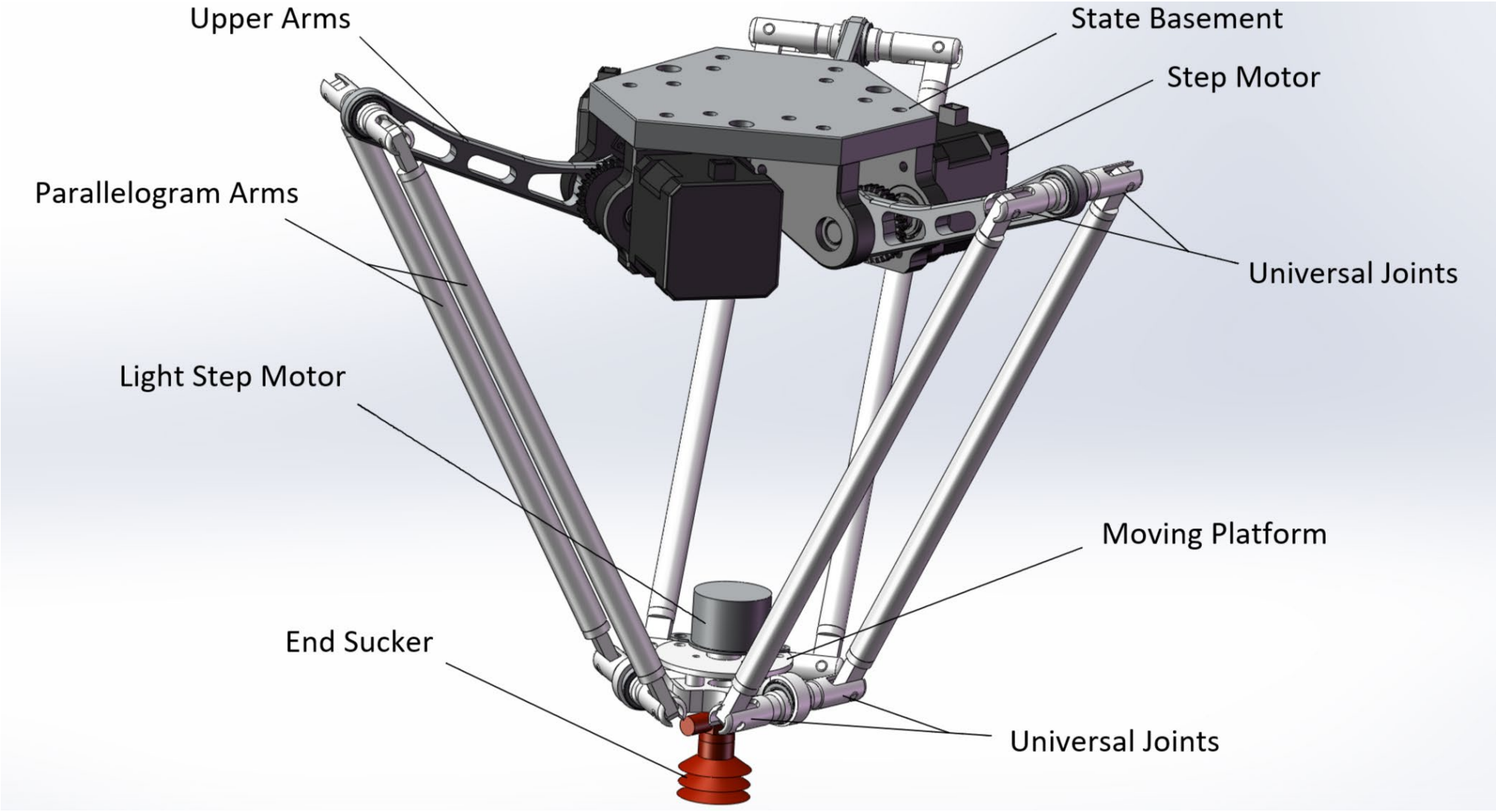

**Figure 1.** The structure of the 4-DOF 3D printed delta robot.

Most of these parts can be produced from 3D printed materials. Three upper arms that are attached with step motors, as well as the static basement with motor mounts and pillows mount are all pre-formed using the Metal 3D Printer [10], with the following machine cutting and drilling. The parallelogram arms, universal joints, and the moving platform are all printed from PLA using the FDM 3D Printer [11]. As shown in Figure 2, these 3D printed parts can be produced and redesigned easily, i.e., accessible to change dimensions or shapes, which makes this delta robot much more open-sourced for further development.

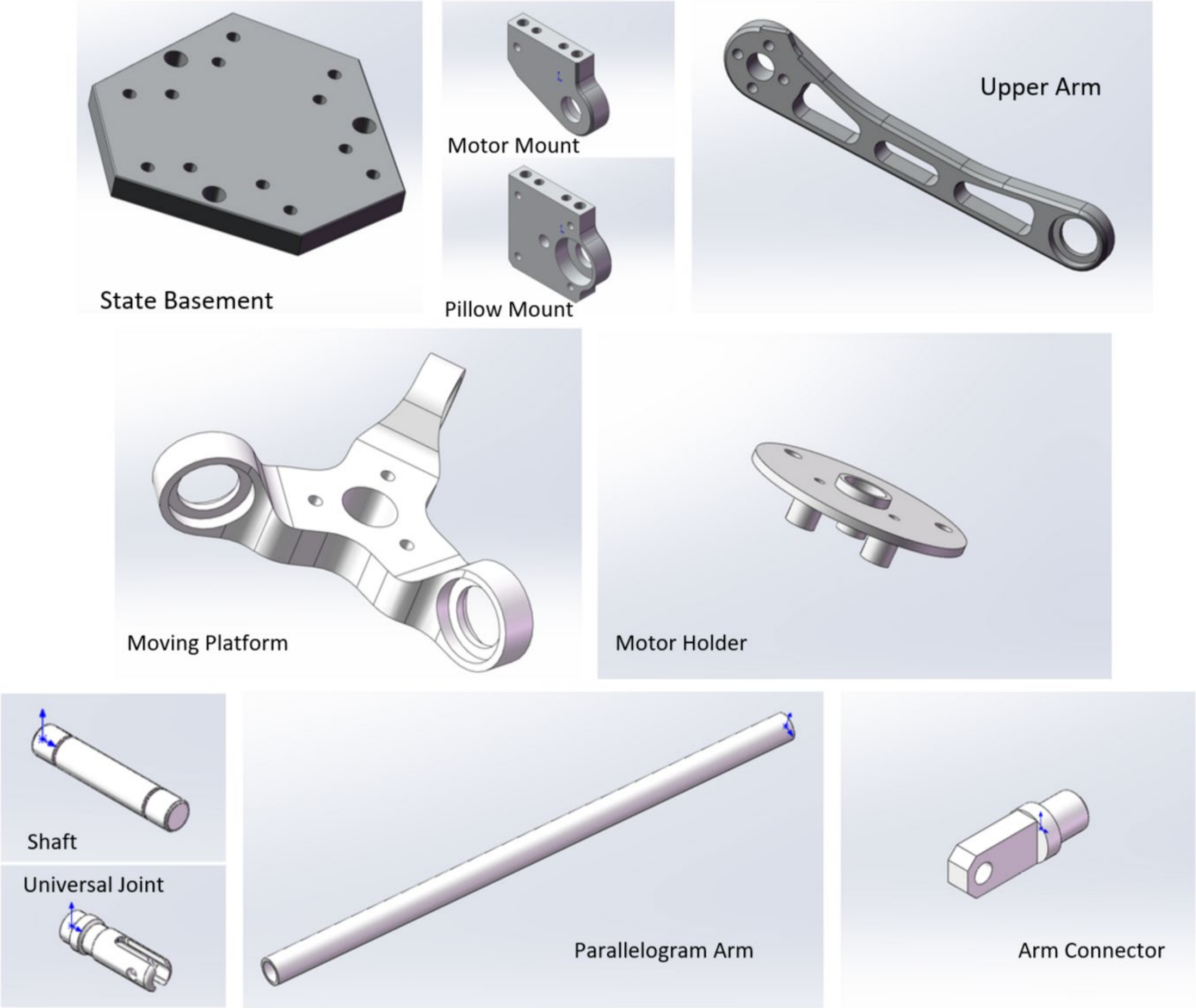

**Figure 2.** The structure of 3D printed parts.

Three parallelogram arms connected with universal joints will make the moving platform always parallel to the horizontal plane, which means the end sucker can do translational movement in X, Y, Z dimensions without rotating. The fourth DOF of this delta robot can be realized by the light-weight step motor on the moving platform shown in Figure 3. This step motor can drive the end sucker to rotate around the Z-axis, and thus, the same for the target sucked on it.

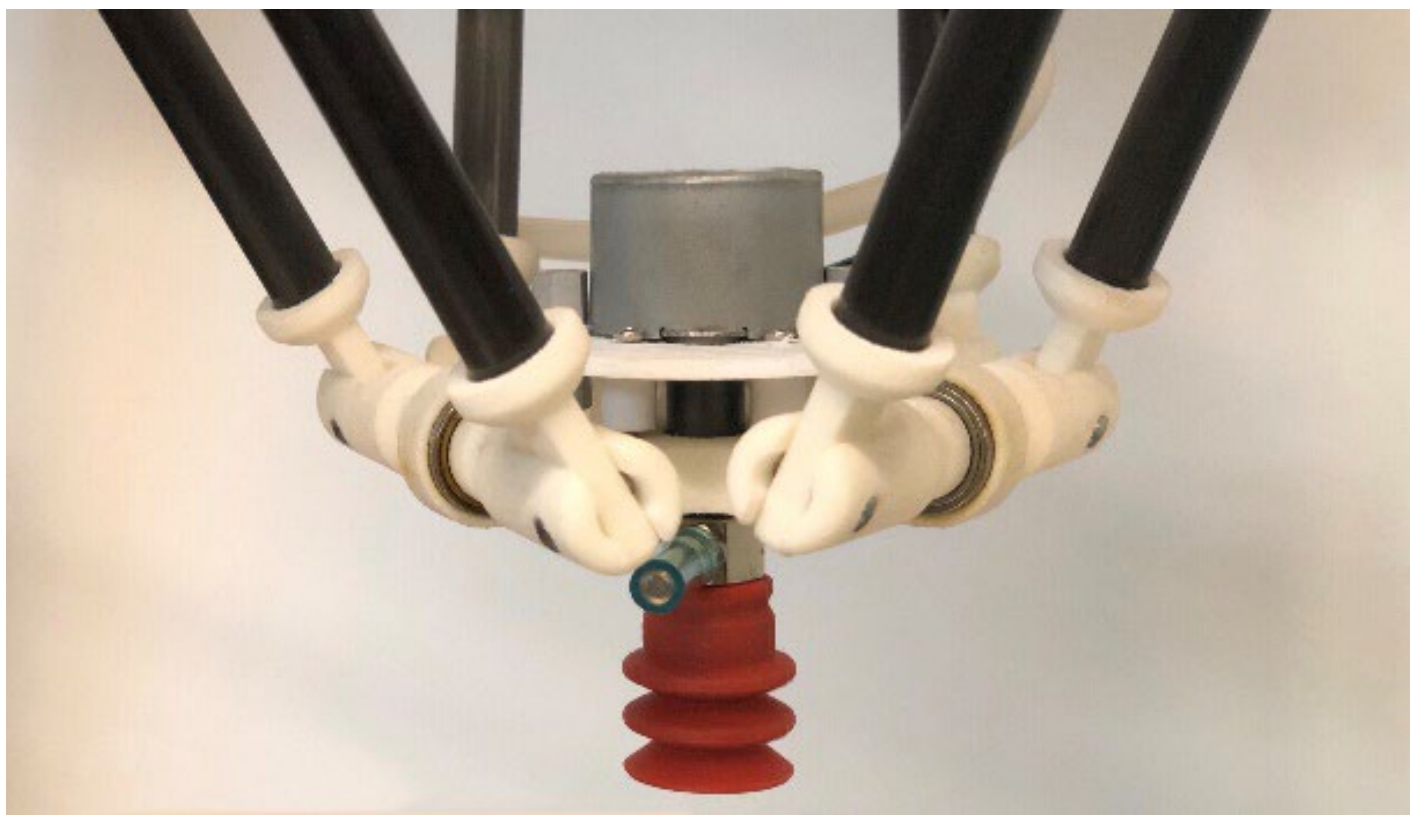

**Figure 3.** The structure of rotating end effector.

The design of dimensions of this 4-DOF 3D-printed delta robot is shown in Table 1. These dimensions, including the arm and end effector lengths, refer to the classic delta robot structure as well as the prescribed workspace design method [12] [13]. The effective length in this table represents the distance between the assembling joints, i.e., f, rf, re, and e, which will be used to calculate the inverse and forward kinematics in the following Chapter 3.

**Table 1.** Dimensions of the 4-DOF 3D-printed delta robot.

| Feature | Value |
| --- | --- |
| Freedom | 4 |
| Static basement radius (f) | 52 mm (effective) |
| Upper arm length (rf) | 96 mm (effective) |
| Parallelogram arm length (re) | 230 mm (effective) |
| Moving platform radius (e) | 30 mm (effective) |
| Upper arm angle range | $-64^0 \sim 36^0$ |
| End effector length range | 35 ~ 60 mm (effective) |
| End effector rotating range | $360^0$ |
| Moving part weight | 500 g |
| Manufacturing cost | $ 800 ~ $ 1,000 |

Cooperated with the image processing, which can detect the target's position in the working area as well as its angle with the reference coordinate, this delta robot can realize picking-rotating-placing operations with the small-sized target, such as the tablet packages and electronic devices. For the whole vision servo process, the delta robot will first pick the target up, and then rotate the target a specific angle to calibrate its posture, and finally place it into the boxes. Together with the programmable control board and motor driver, this delta robot offers excellent developing prospects for picking and sorting operations.

## 3. Dynamic Model and Motion Planning

According to the above structure, the static basement and moving platform can be simplified as two equilateral triangles, which is shown in Figure 4. Joint angles of these three arms can be settled as $\theta_1$, $\theta_2$, $\theta_3$, and point $E_o$ will be the end center position with the coordinate as $x_o$, $y_o$, $z_o$. The length of $OF_1$, $F_1J_1$, $J_1E_1$ and $E_1E_o$ can be designated as f, rf, re and e. And with the original point at the center of the static basement, X, Y, Z axes can be set up to construct delta robot’s mathematical model.

In order to control this delta robot, two main kinematic problems must be solved [14]. First, with the known specific end center position $E_o$ ($x_o$, $y_o$, $z_o$), three corresponding upper-arm angles ($\theta_1$, $\theta_2$, $\theta_3$) should be calculated and reached to realize the real-time control. This calculation process is called the inverse kinematics. On the contrary, with the known arm angles $(\theta_1, \theta_2, \theta_3)$, the delta robot’s end center position $E_o$ $(x_o, y_o, z_o)$ should also be obtained, so that calibration and error detection can be realized during the control time. This calculation process is called the forward kinematics. The following parts will introduce the deduction of these functions in detail.

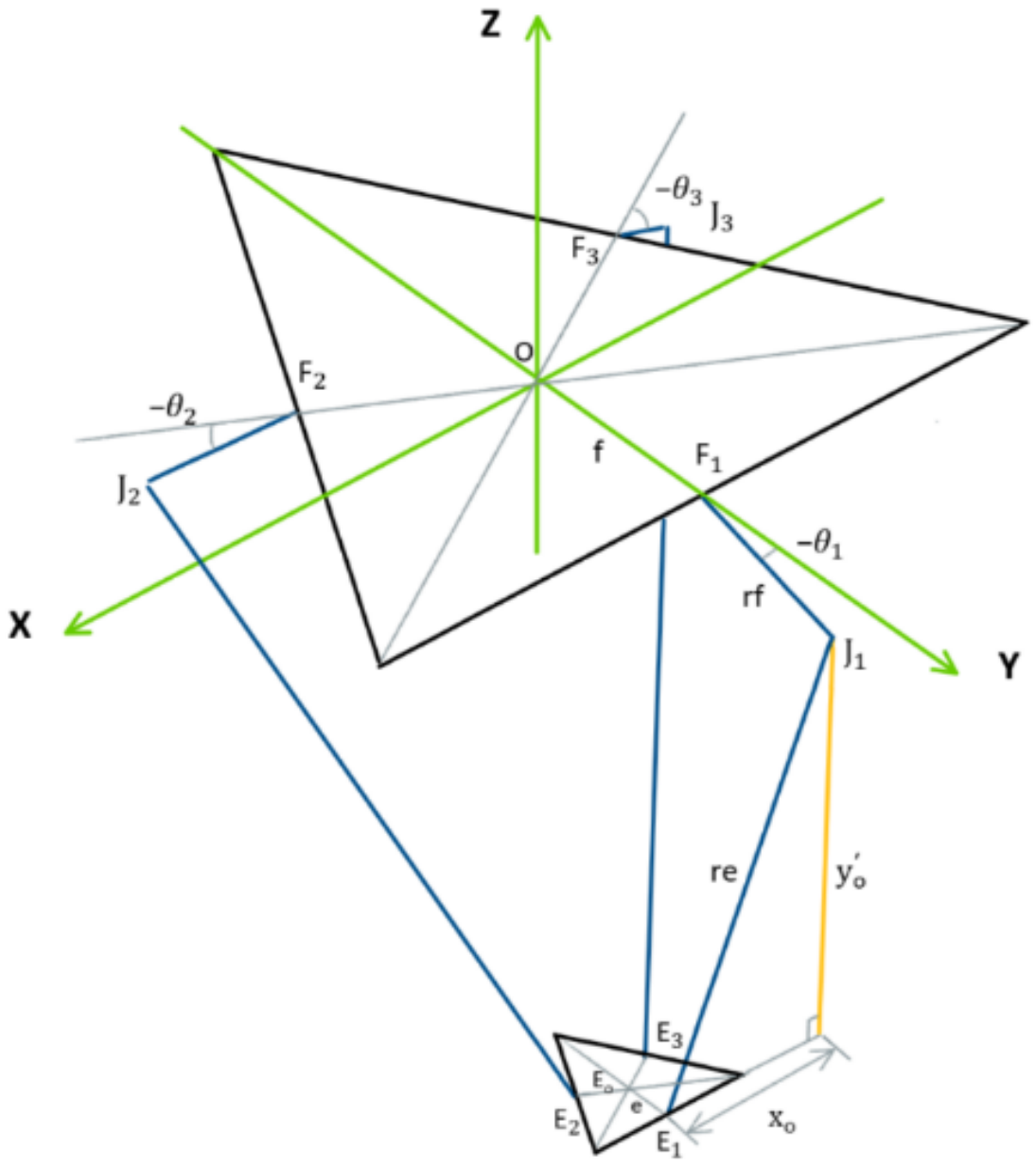

**Figure 4.** Delta robot simplified model.

## *3.1. Inverse Kinematics*

Delta robot inverse kinematics is the process to get three upper-arm angles $(\theta_1, \theta_2, \theta_3)$ from the position of end center $E_o$ $(x_o, y_o, z_o)$. Based on the above reference frame, we can first analyze arm1, whose projection model is shown in Figure 5, to get its relationship between end center position, and then generalize that relationship to the arm2 and arm3. Since the reference frame is chosen with the origin at the center of the static basement, z-coordinate of the end center will always be negative.

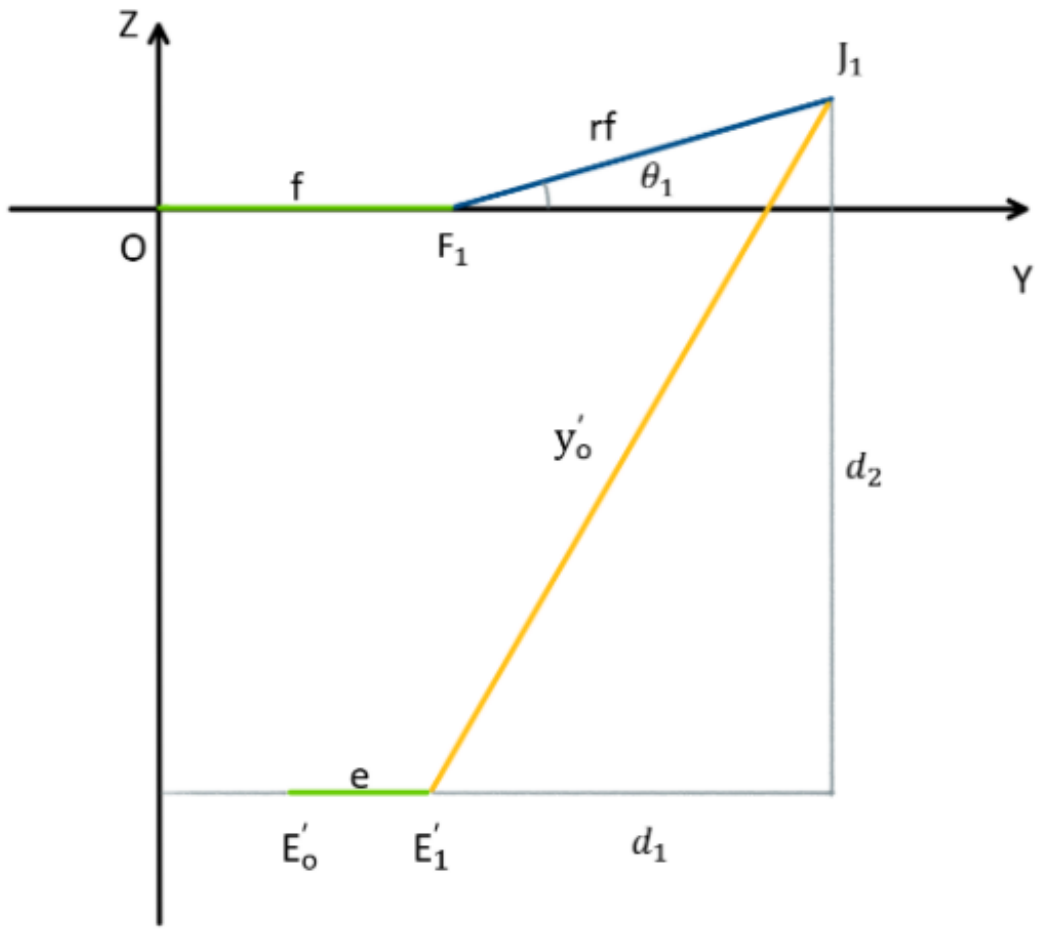

**Figure 5.** Projection model of arm 1 on the Y-Z plane.

$$r_e^2 - x_0^2 = y_0'^2, \tag{1}$$

$$d_1^2 + d_2^2 = y_0'^2, \tag{2}$$

$$d_1^2 + d_2^2 = r_e^2 - x_0^2, \tag{3}$$

$$d_1 = (f + rf \cdot \cos\theta_1) - (y_0 + \mathrm{e}), \tag{4}$$

$$T = f + y_0 - \mathrm{e}, \tag{5}$$

$$d_1 = T + rf \cdot \cos\theta_1, \tag{6}$$

$$d_2 = -z_0 + rf \cdot \sin\theta_1, \tag{7}$$

Use Equation (5) to Simplify the above Equation (4) to (6), and then, substitute (6) and (7) into (3) to get the following equations.

$$2T \cdot rf \cdot \cos\theta_1 - 2z_0 \cdot rf \cdot \sin\theta_1 = r_e^2 - x_0^2 - T^2 - rf^2 - z_0^2, \tag{8}$$

$$K = r_e^2 - x_0^2 - T^2 - rf^2 - z_0^2, \tag{9}$$

$$2T \cdot rf \cdot \cos\theta_1 - 2z_0 \cdot rf \cdot \sin\theta_1 = K, \tag{10}$$

In Equation (10), $T, rf, z_0, K$ can all be obtained directly, and thus, $\theta_1$ is the only unknown parameter. Therefore, Equation (10) can be solved to get the value of $\theta_1$. Using $t$ to represent $cos\,\theta_1$ and $sin\,\theta_1$, Equation (10) can be transferred to (13), which is a quadratic function.

$$cos\,\theta_1 = \frac{1-t^2}{1+t^2},\ sin\,\theta_1 = \frac{2t}{1+t^2},\ t = tan\frac{\theta_1}{2}, \tag{11}$$

$$2T \cdot rf \cdot \frac{1-t^2}{1+t^2} - 2z_0 \cdot rf \cdot \frac{2t}{1+t^2} = K, \tag{12}$$

$$(K + 2T \cdot rf)t^2 + (4z_0 \cdot rf)t + (K - 2T \cdot rf) = 0\ , \tag{13}$$

Simplify Equation (13) to (14) and get the solution of $t$ and $\theta_1$ accordingly.

$$e_1t^2 + e_2t + e_3 = 0, \tag{14}$$

$$e_1 = K + 2T \cdot rf, \tag{15}$$

$$e_2 = 4z_0 \cdot rf, \tag{16}$$

$$e_3 = k - 2T \cdot rf, \tag{17}$$

$$t = tan\frac{\theta_1}{2} = \frac{-e_2 \pm \sqrt{e_2^2 - 4e_1e_3}}{2e_1}, \tag{18}$$

$$\theta_1 = 2\,tan^{-1}\left(\frac{-e_2 \pm \sqrt{e_2^2 - 4e_1e_3}}{2e_1}\right), \tag{19}$$

Equation (19) shows the relationship between one arm’s angle $\theta_1$ and the end center position $E_o$ ($x_o$, $y_o$, $z_o$). Generalization of this relationship can be done by using the cooperation relationship of three arms, i.e., Equation (20). The following equations are the summary for the delta robot inverse kinematics.

$$[x_i\ y_i\ z_i] = [x_0\ y_0\ z_0]\begin{bmatrix} cos\,\emptyset_i & -sin\,\emptyset_i & 0 \\ sin\,\emptyset_i & cos\,\emptyset_i & 0 \\ 0 & 0 & 1 \end{bmatrix}, \tag{20}$$

$$\emptyset_1 = 0^0,\ \emptyset_2 = 120^0,\ \emptyset_3 = 240^0, \tag{21}$$

$$T = f - y_i - e, \tag{22}$$

$$K = r_e^2 - x_i^2 - T^2 - rf^2 - z_i^2, \tag{23}$$

$$e_1 = K + 2T \cdot rf, \tag{24}$$

$$e_2 = 4z_i \cdot rf, \tag{25}$$

$$e_3 = K - 2T \cdot rf, \tag{26}$$

$$\theta_i = 2\,tan^{-1}\left(\frac{-e_2 \pm \sqrt{e_2^2 - 4e_1e_3}}{2e_1}\right), \tag{27}$$

## *3.2. Forward Kinematics*

Opposite to the Inverse Kinematics, Delta Robot Forward Kinematics is the process to calculate the end center position ($x_o$, $y_o$, $z_o$) from three upper arms’ angles ($\theta_1$, $\theta_2$, $\theta_3$). As shown in Figure 6, parallelogram arms $J_1E_1$, $J_2E_2$ and $J_3E_3$ can freely rotate around universal joints $J_1$, $J_2$ and $J_3$, forming three spheres with radius re. Based on that, we can use the transition vectors $\overrightarrow{E_1E_0}$, $\overrightarrow{E_2E_0}$ and $\overrightarrow{E_3E_0}$ to move the centers of three spheres from joints $J_1$, $J_2$ and $J_3$ to $J_1'$, $J_2'$ and $J_3'$. After this transition, all three spheres will intersect in one point: $E_o$ ($x_o$, $y_o$, $z_o$).

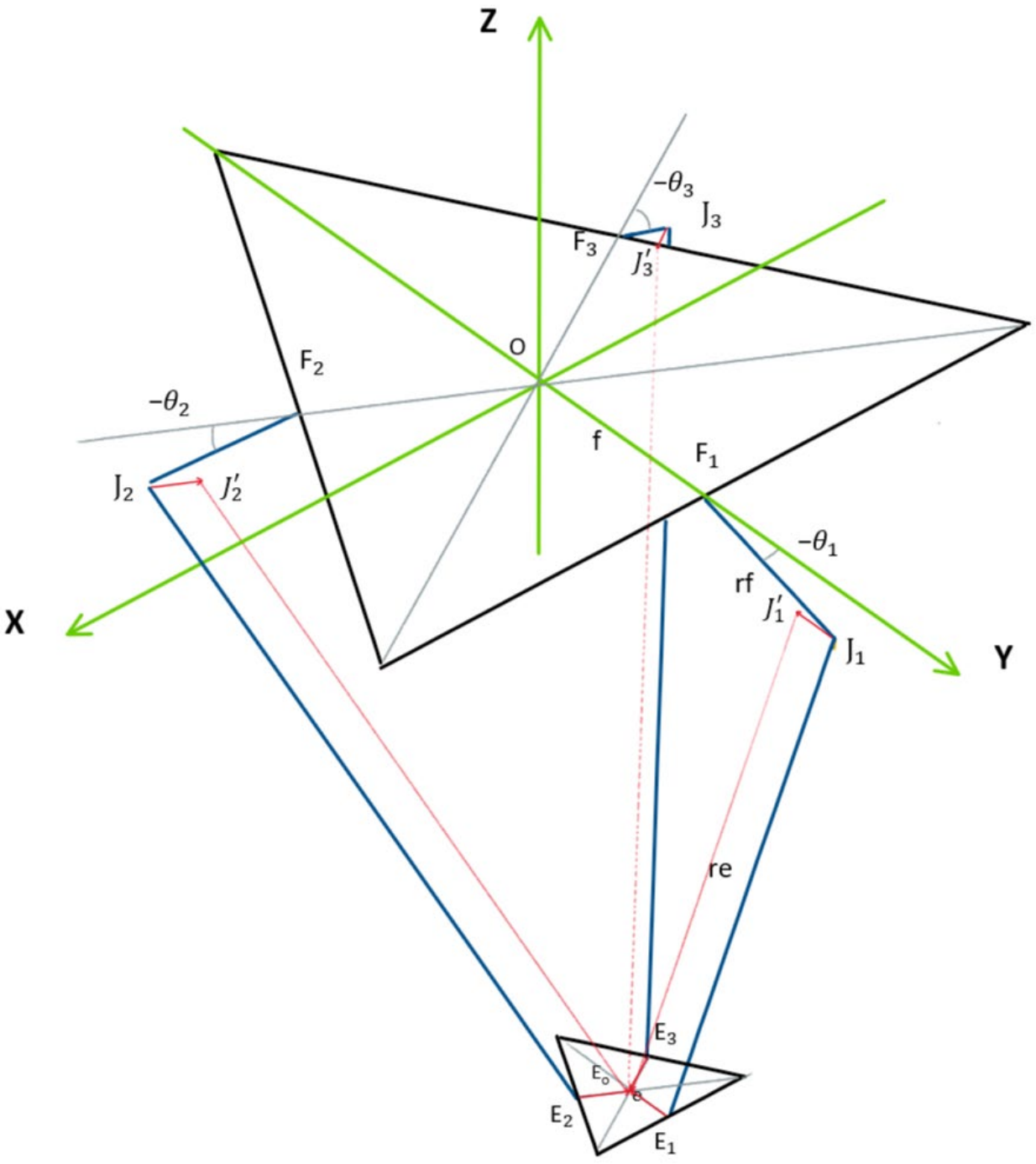

**Figure 6.** Simplified model for forward kinematics.

Coordinates of sphere centers $J_1'(x_1', y_1', z_1')$, $J_2'(x_2', y_2', z_2')$, $J_3'(x_3', y_3', z_3')$ can be obtained using the projection model shown in Figure 7, as following. Since three upper arms’ angles $\theta_1$, $\theta_2$, $\theta_3$ are all known, $J_1'$, $J_2'$ and $J_3'$ can be calculated accordingly, and can be viewed as known values.

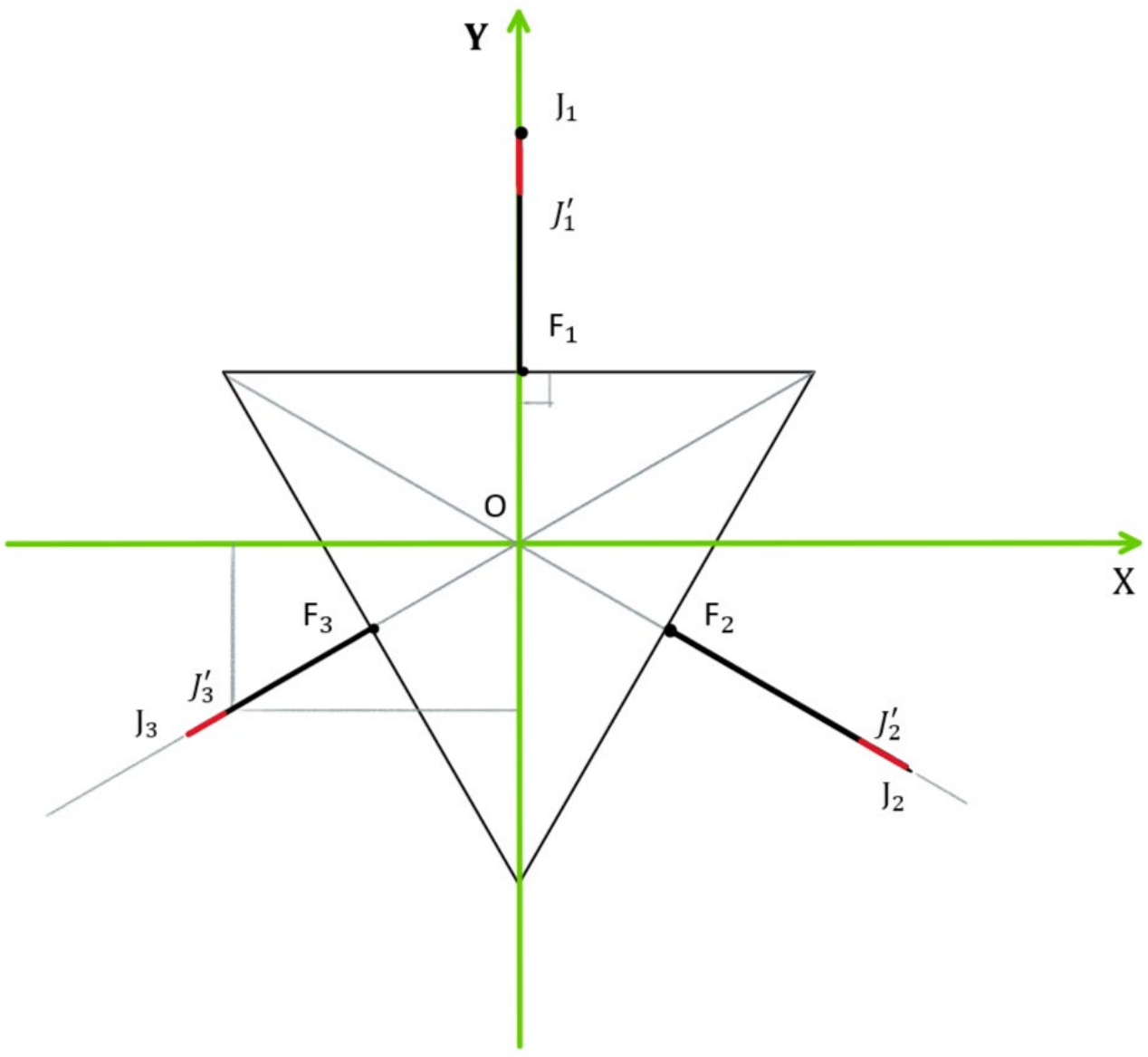

**Figure 7.** Projection model of delta robot on X-Y plane.

$$OF_1 = OF_2 = OF_3 = f, \tag{28}$$

$$F_1J_1 = r_f \, cos \, \theta_1 , F_2J_2 = r_f \, cos \, \theta_2 , F_3J_3 = r_f \, cos \, \theta_3, \tag{29}$$

$$J_1J_1' = J_2J_2' = J_3J_3' = e, \tag{30}$$

$$J_1' \ (0, f + r_f \cos\theta_1 - e, r_f \sin\theta_1), \tag{31}$$

$$J_2' \ ((f + r_f \cos\theta_2 - e)\cos 30^o, -(f + r_f \cos\theta_2 - e)\sin 30^o, r_f \sin\theta_2), \tag{32}$$

$$J_3' \ (-(f + r_f \cos\theta_3 - e)\cos 30^o, -(f + r_f \cos\theta_3 - e)\sin 30^o, r_f \sin\theta_3), \tag{33}$$

These three center points $J_1'(x_1', y_1', z_1')$, $J_2'(x_2', y_2', z_2')$, $J_3'(x_3', y_3', z_3')$ are all known, and each corresponding to a sphere, which will pass the point $E_o$ ($x_o$, $y_o$, $z_o$). Using the sphere radius constraint, Equations (34), (35) and (36) can be obtained to solve the $x_o$, $y_o$, $z_o$.

$$(x_0 - x_1')^2 + (y_0 - y_1')^2 + (z_0 - z_1')^2 = r_e^2, \tag{34}$$

$$(x_0 - x_2')^2 + (y_0 - y_2')^2 + (z_0 - z_2')^2 = r_e^2, \tag{35}$$

$$(x_0 - x_3')^2 + (y_0 - y_3')^2 + (z_0 - z_3')^2 = r_e^2, \tag{36}$$

To simplify, the above three Equations (34), (35) and (36) can be reformulated in (37), (38) and (39). Meanwhile, Equation (40) will be introduced to replace the complex form, as well as reducing the calculation load.

$$x_0^2 + y_0^2 + z_0^2 - 2x_1'x_0 - 2y_1'y_0 - 2z_1'z_0 = r_e^2 - {x_1'}^2 - {y_1'}^2 - {z_1'}^2, \tag{37}$$

$$x_0^2 + y_0^2 + z_0^2 - 2x_2'x_0 - 2y_2'y_0 - 2z_2'z_0 = r_e^2 - {x_2'}^2 - {y_2'}^2 - {z_2'}^2, \tag{38}$$

$$x_0^2 + y_0^2 + z_0^2 - 2x_3'x_0 - 2y_3'y_0 - 2z_3'z_0 = r_e^2 - {x_3'}^2 - {y_3'}^2 - {z_3'}^2, \tag{39}$$

$$w_i = x_i^2 + y_i^2 + z_i^2, \tag{40}$$

Equations (41), (42) and (43) can be get from (37) - (38), (37) - (39) and (38) – (39) respectively.

$$(x_1' - x_2')x_0 + (y_1' - y_2')y_0 + (z_1' - z_2')z_0 = (w_1 - w_2) \ / \ 2, \tag{41}$$

$$(x_1' - x_3')x_0 + (y_1' - y_3')y_0 + (z_1' - z_3')z_0 = (w_1 - w_3)/2, \tag{42}$$

$$(x_2' - x_3')x_0 + (y_2' - y_3')y_0 + (z_2' - z_3')z_0 = (w_2 - w_3) / 2, \tag{43}$$

Since the above three equations have only three unknown parameters: $x_0$, $y_0$ and $z_0$, for the calculation, $x_0$ and $y_0$ can be represented by $z_0$, with the parameters $a_1, b_1, a_2, b_2$, as shown in Equations (44) and (45).

$$x_0 = a_1 z_0 + b_1, \tag{44}$$

$$y_0 = a_2 z_0 + b_2, \tag{45}$$

The parameters $a_1, b_1, a_2, b_2$ can be known by plugging the Equations (44) and (45) into Equations (41), (42) and (43). The result is shown as following equations.

$$a_1 = \frac{1}{d}[(z_2' - z_1')(y_3' - y_1') - (z_3' - z_1')(y_2' - y_1')], \tag{46}$$

$$b_1 = -\frac{1}{2d}[(w_2 - w_1)(y_3' - y_1') - (w_3 - w_1)(y_2' - y_1')], \tag{47}$$

$$a_2 = -\frac{1}{d}[(z_2' - z_1')x_3' - (z_3' - z_1')x_2'], \tag{48}$$

$$b_2 = \frac{1}{2d}[(w_2 - w_1)x_3' - (w_3 - w_1)x_2'], \tag{49}$$

$$d = (y_2' - y_1')x_3' - (y_3' - y_1')x_2' \tag{50}$$

Substitute Equations (44) and (45), with the known parameters $a_1, b_1, a_2, b_2$, into Equation (41) to get the following Equation (51).

$$(a_1^2 + a_2^2 + 1){z_0}^2 + 2[a_1 + a_2(b_2 - y_1) - z_1]z_0 + b_1^2 + (b_2 - y_1)^2 + z_1^2 - r_e^2 = 0 \tag{51}$$

Finally, $z_0$ can be solved from this quadratic function, which will be the smallest negative equation root. After this, $x_0$ and $y_0$ can be obtained from Equations (44) and (45) respectively。

### *3.3. Kinematics Verification*

Verification of the above inverse and forward kinematics is shown in Figure 8. The forward points are calculated using the corresponding angles $\theta_1$, $\theta_2$, $\theta_3$ outputted from the inverse kinematics, where the test samples are designed as a circle with radius as 80 mm and the central point as (0, 0, -240).

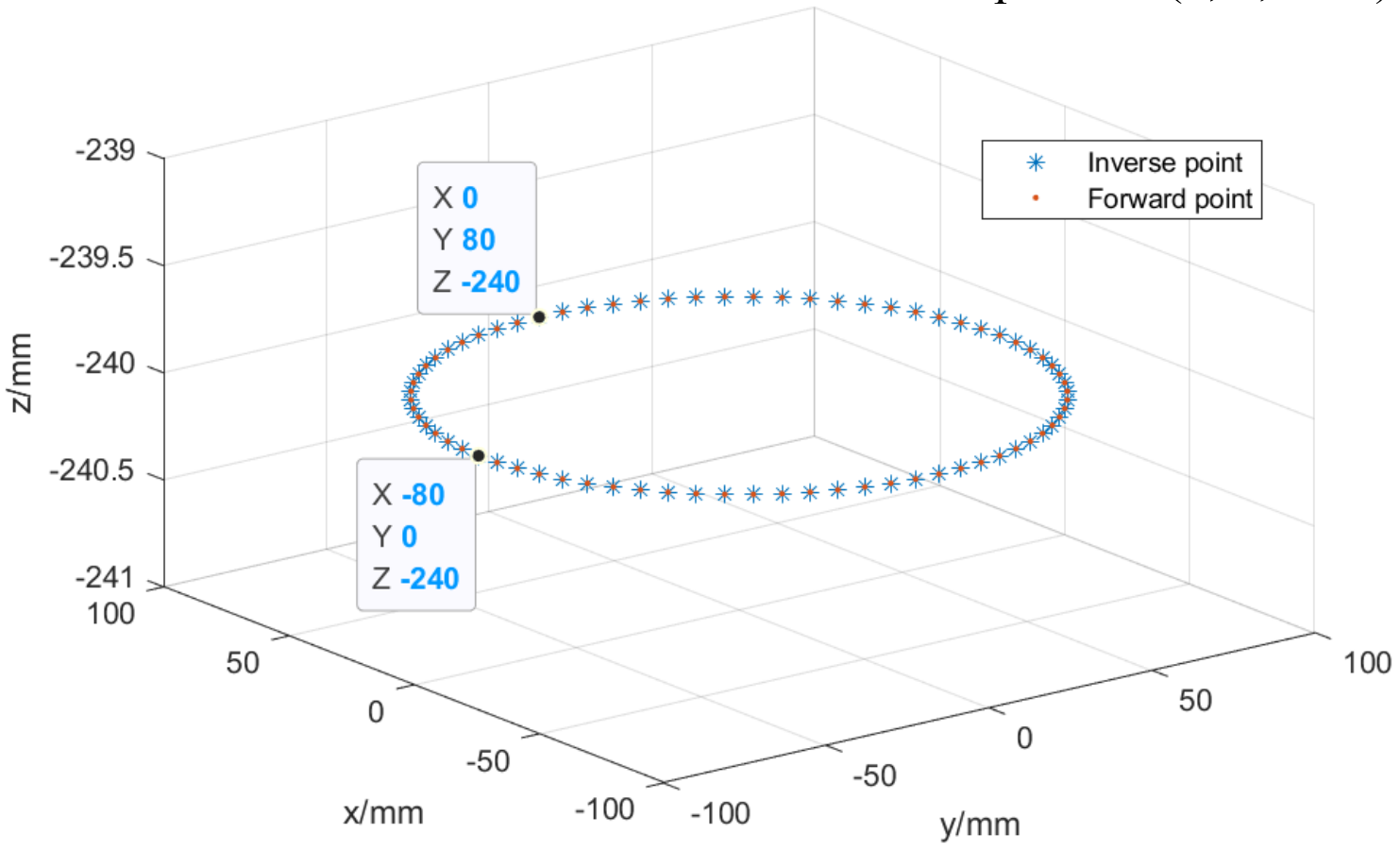

**Figure 8.** Inverse and forward kinematics verification with circular sample points.

The position error, i.e., the distance between the above inverse points and forward points, is shown in Figure 9. According to this data, the algorithm error of inverse and forward kinematics can be controlled within 0,003 mm, and thus can be ignored.

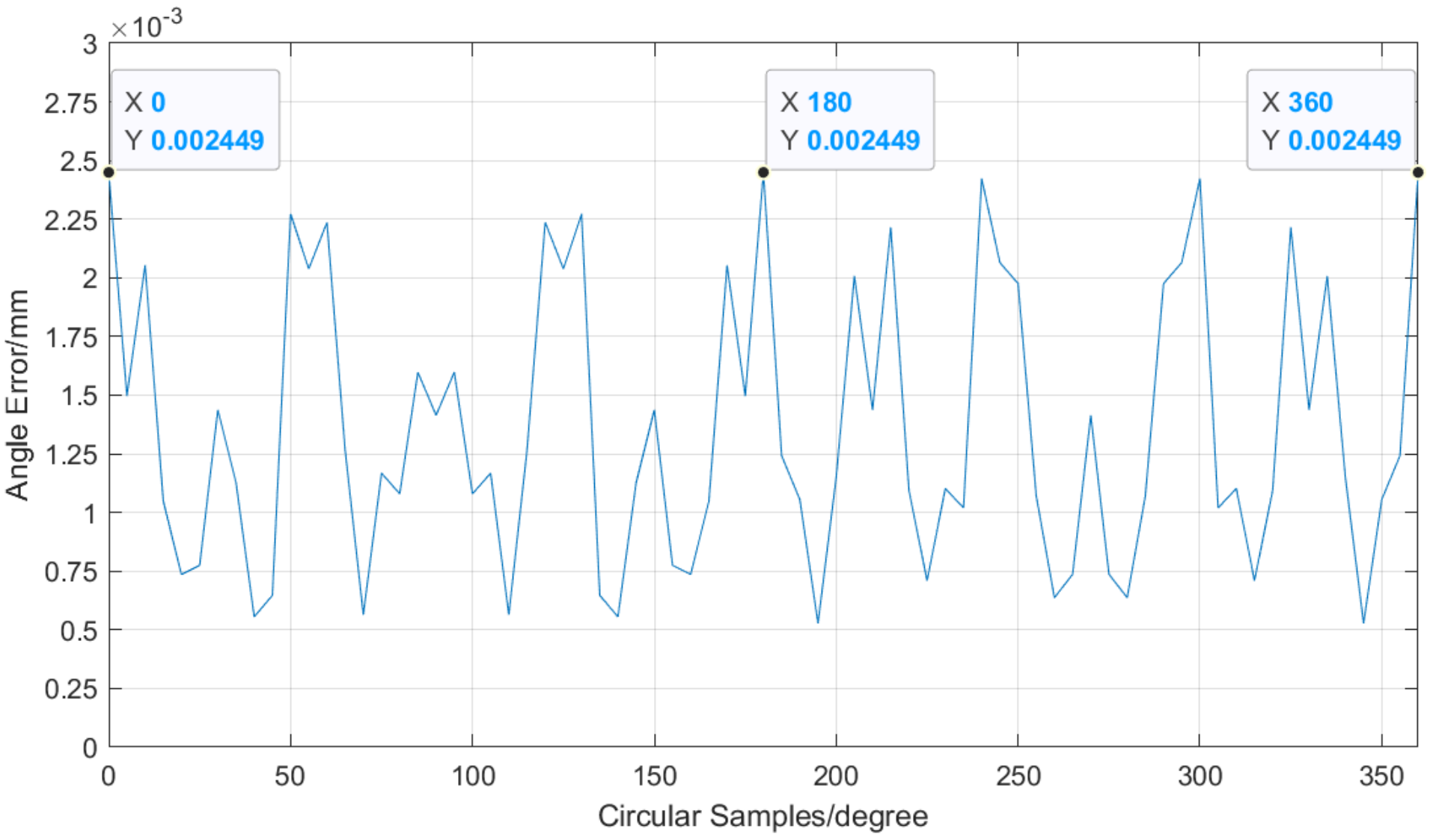

**Figure 9.** Position error with circular sample points.

### *3.4. Operation Range Design*

Using the above inverse and forward kinematics, as well as the dimensions of this delta robot, i.e., f, rf, re, e, the upper arm angle range, and the end effector length shown in Table 1, theoretical motion space of the end effector can be deduced [15], which is drawn in Figure 10. Based on that, the safe operation region of this delta robot can be further designed to avoid potential overshoot and reshape the working area by constraining the motion [16]. Dimensions of these two regions are specified in Table 2.

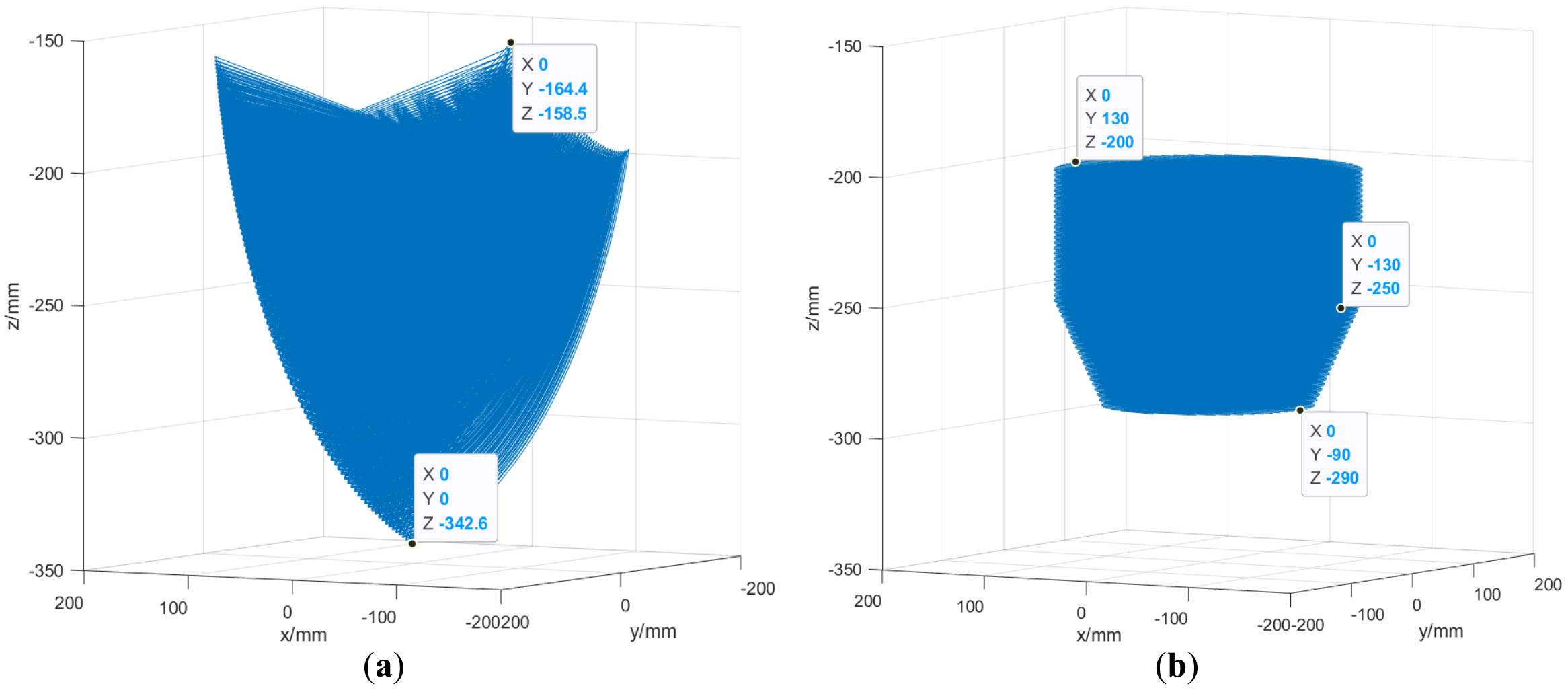

**Figure 10.** (**a**) Theoretical motion space of the end effector; (**b**) Safe operation region design

**Table 2.** Motion range of the delta robot.

| Range | Value |
| --- | --- |
| Theoretical motion height | -158.5 ~ -342.6 mm |
| Theoretical Motion max-radius | 164.4 mm |
| Safe operation height | -200 ~ -290 mm |
| Safe operation max-radius | 90 ~ 130 mm |

The dynamic control system of this delta robot will be designed with the constraint of the end effector motion in the safe operation region.

## 4. System Design and Control Method

The whole 4-DOF 3D printed delta robot is shown in Figure 11. This system can be divided into three main parts: delta robot body, self-designed control driver, and vision-servo system.

## *4.1. System Overall Design*

The delta robot body mainly consists of a static basement with step motors and limit switches, upper arms and parallelogram arms connected with universal joints, moving platform attached with light step motor and rotating end sucker. Using the inverse & forward kinematics discussed above, real-time position control, error detection, and calibration can be realized.

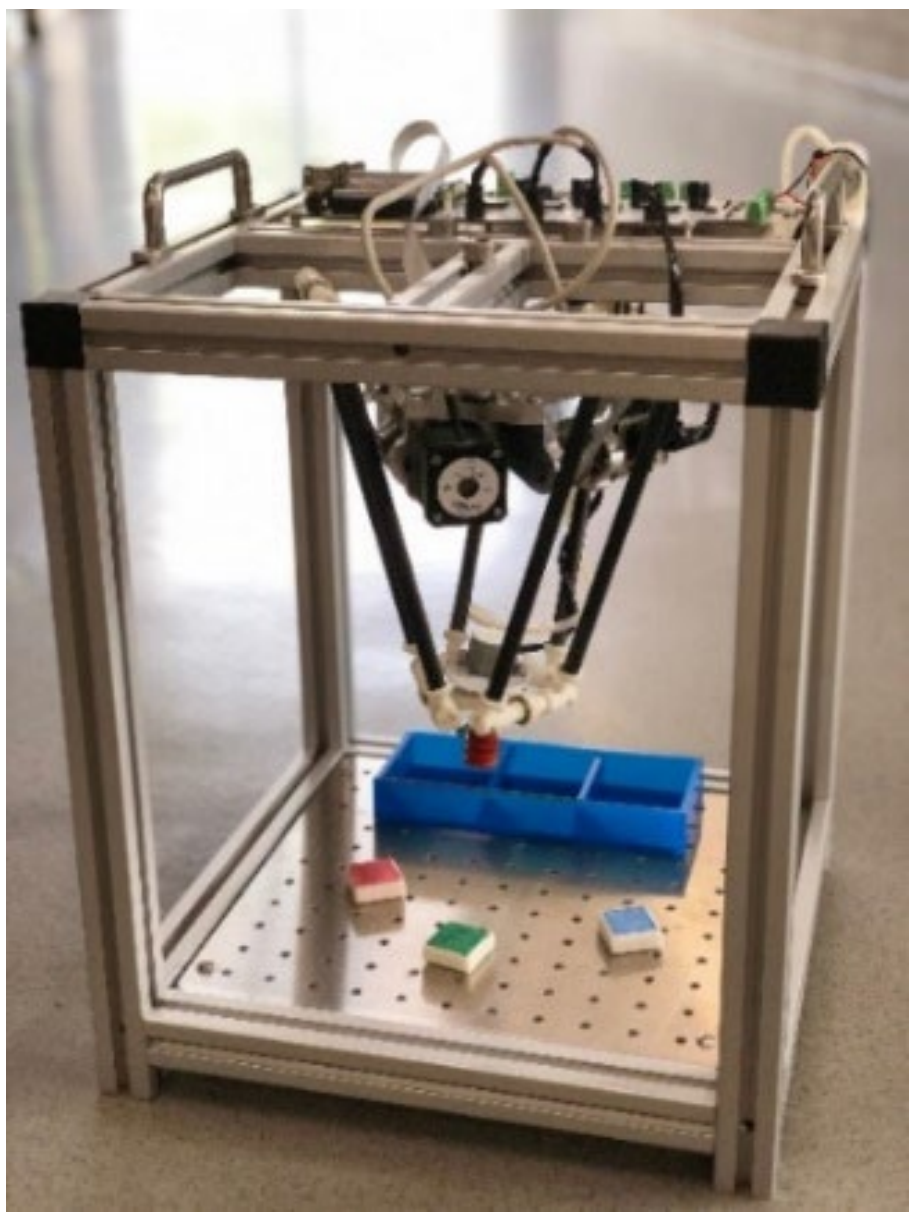

**Figure 11.** 4-DOF 3D printed delta robot system

The Slush Engine motor driver is on the top of the metal frame. It is a self-designed intermediate device that connects the step motor, microcontroller, and power source together. For this system, the control board is chosen as Raspberry Pi: a single-board computer in Linux which can realize powerful functions. The self-designed motor driver, together with Raspberry Pi, offers excellent developing prospects, making this system much more open-sourced and re-programmable. The detailed programmable control method will be discussed later.

The vision detector is a Raspberry Pi camera fixed on the top of the working area. Before each pick-up time, this camera will first take a picture of the target area, and then send it to the Raspberry Pi, which will do the image processing like detecting the target's position in the working area as well as its angle with the reference coordinate. The image processing and vision servo system will be discussed later in detail. The whole hardware system design is shown in Figure 12.

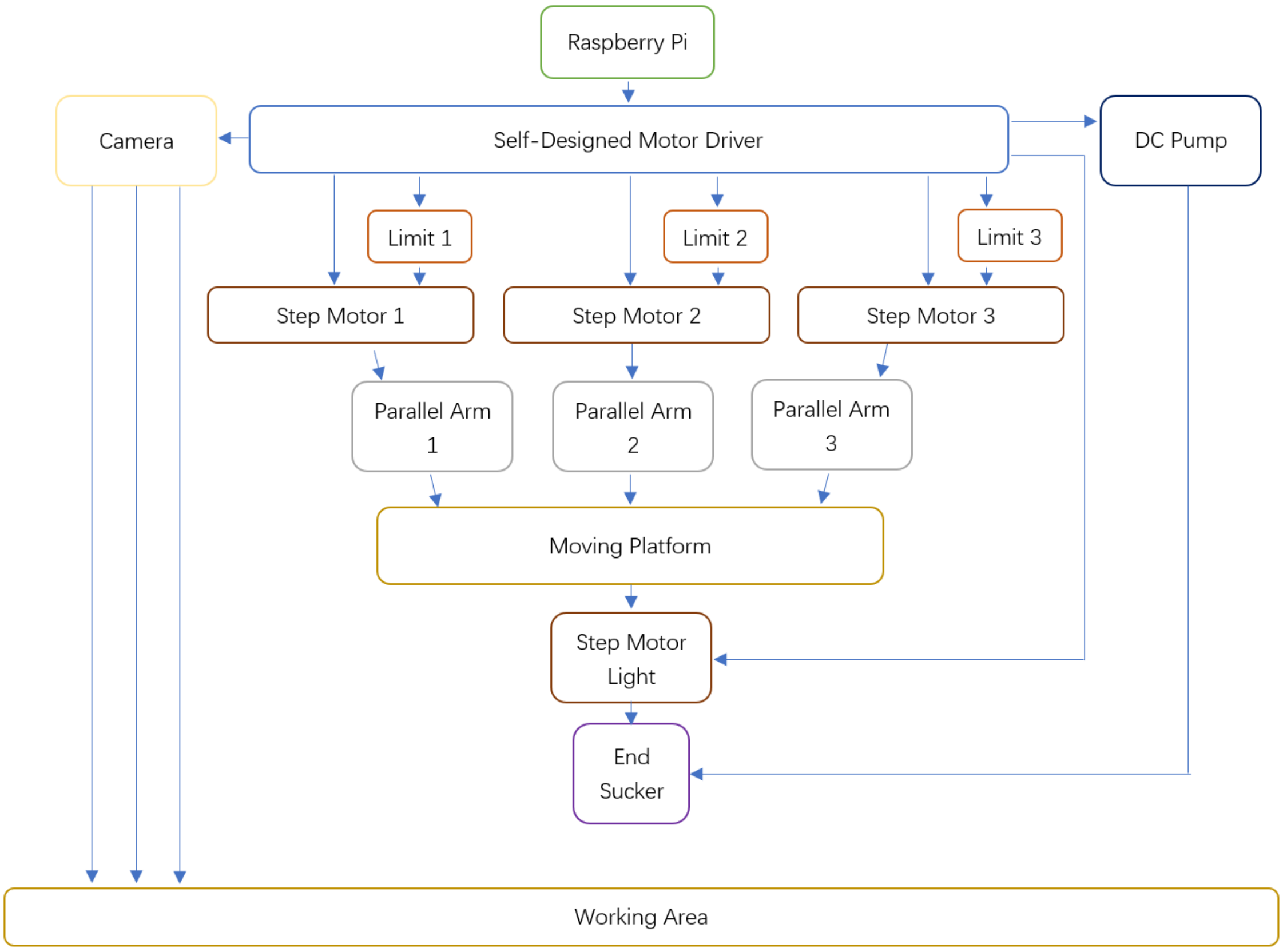

**Figure 12.** Hardware connection of delta robot.

### *4.2. Programmable Control Method*

This delta robot's programmable control system will be realized by the self-designed driver board and raspberry Pi, as shown in Figure 13. The ‘Slush Engine Model X’ is an integrated control driver specially designed for this 4-DOF delta robot, which has an open-sourced Python library designed for raspberry Pi. It has the ability to control the step motor’s position, velocity and acceleration, with the over current, voltage and step-skip protection, as well as realizing multi step motors’ simultaneously control.

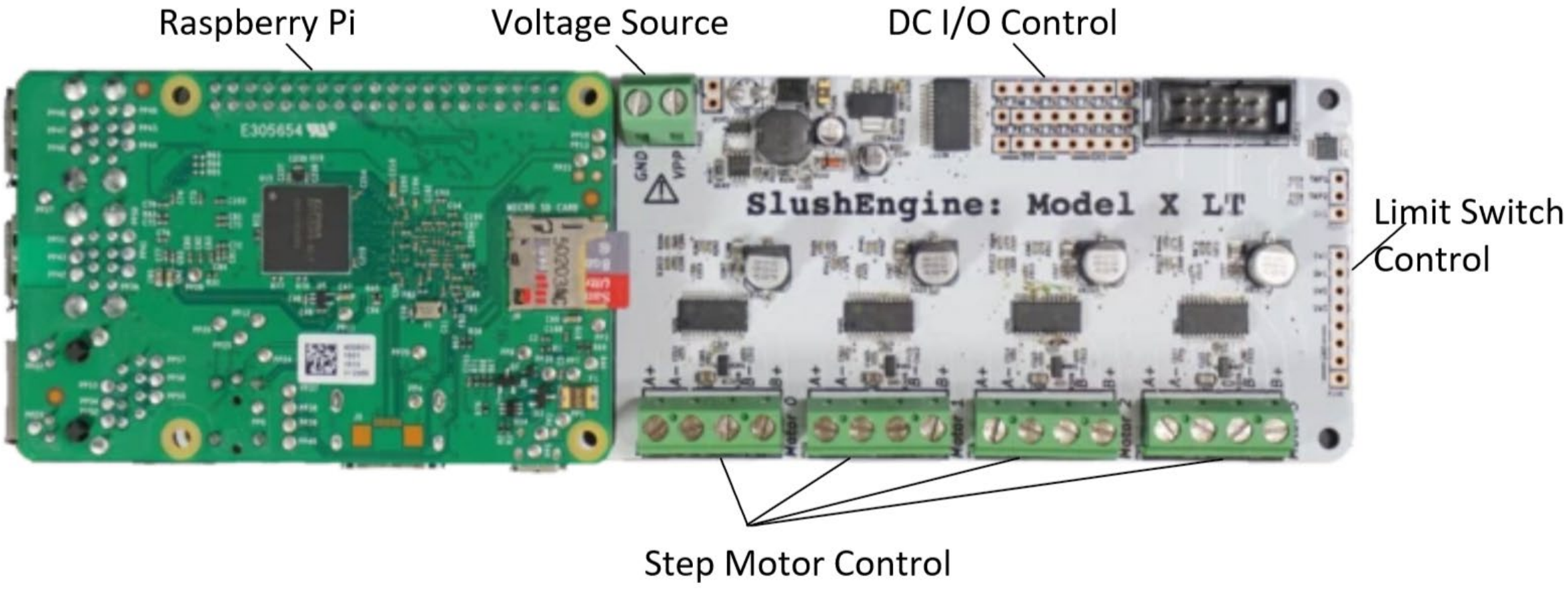

**Figure 13.** Self-designed slush engine model x.

This Slush Engine was equipped with step motor terminals, limit switch terminals, as well as the I/O terminals for DC motors and encoders. With high driving capabilities, it can drive up to four step motors with encoders, and four corresponding limit switches at the same time. The datasheet of the slush engine is shown in Table 3.

**Table 3.** Datasheet of the slush engine

| Parameter | | Value |
|---|---|---|
| Supply voltage | | 9 ~35 V |
| Current protection | | 5 A Max |
| Drive capacity | Raspberry Pi | 1 |
| | Step motor | 4 |
| | Limit Switch | 4 |
| | I/O terminal | 16 |
| | Ground | 8 |

Using the Slush Engine's Python library specially designed for Raspberry Pi, some basic control for the delta robot can be easily realized, including moving step motors, getting current position, outputting DC signal, calibrating and so on. This Python library is totally open-sourced, which can be expanded and modified according to different applications. Nevertheless, the functions designed in this Slush library are already powerful enough and also easy to operate. The basic functions in this Python library are shown in Table 4.

**Table 4.** Head file functions of the slush engine.

| Function | Operation |
|---|---|
| setCurrent( ) | Limit the current |
| setSpeed( ) | Set the speed range |
| setAccel( ) | Set the acceleration range |
| getPosition( ) | Read the current position from encoder |
| getSpeed( ) | Read the current speed from encoder |
| goUntilPress( ) | Go up until reach the limit switch |
| run( ) | Run with a specific speed |
| move( ) | Turn a specific angle |
| goTo( ) | Move to a specific position |
| waitMoveFinish( ) | Wait until movement finished |
| setAsHome( ) | Set the motor position to be zero |
| goHome( ) | Return the motor to the zero position |
| free( ) | Release the arm |
| setIOState( ) | Output or read DC signal |

### *4.3. Step Motor Close-loop Control Method*

The main actuators of this delta robot include three upper arm step motors with encoders, three corresponding limit switches, one light rotating end step motor, and one DC pump for the end sucker, all of which can be controlled properly using Raspberry Pi and Slush Engine. Datasheet of the upper arm step motor and rotating end step motor is shown in Table 5.

**Table 5.** Datasheet of the step motor.

| Parameter | Upper arm step motor | End effector step motor |
|---|---|---|
| Model | 57BYGH250C408-P4.5.3D | 50BYJ21230 |
| Phase number | 2 | 2 |
| Step Angle | $1.8^0$ | $3.75^0$ |
| Voltage | 12 V | 12 V |
| Current | 3 A | 0.4 A |
| Phase Resistance | 0.4 $\Omega$ | 30 $\Omega$ |
| Maximum Static Torque | 9 Kg.cm | 0.4 N.m |
| Weight | 0.8 Kg | 80 g |
| Encoder Voltage | 5 VDC | \ |

Due to the step motor’s mechanical structure and drive property, feedback control method should be deployed to eliminate the potential error [17,18], including the step motors’ mechanical motion error, the step loss and slipping of the transmission component under the external disturbance, as well as the control signal deviation from the Slush Engine or Raspberry Pi. The step motor feedback control method, as shown in Figure 14, can realize precise angle motion of the upper arm, and thus will reduce the position error of the end effector.

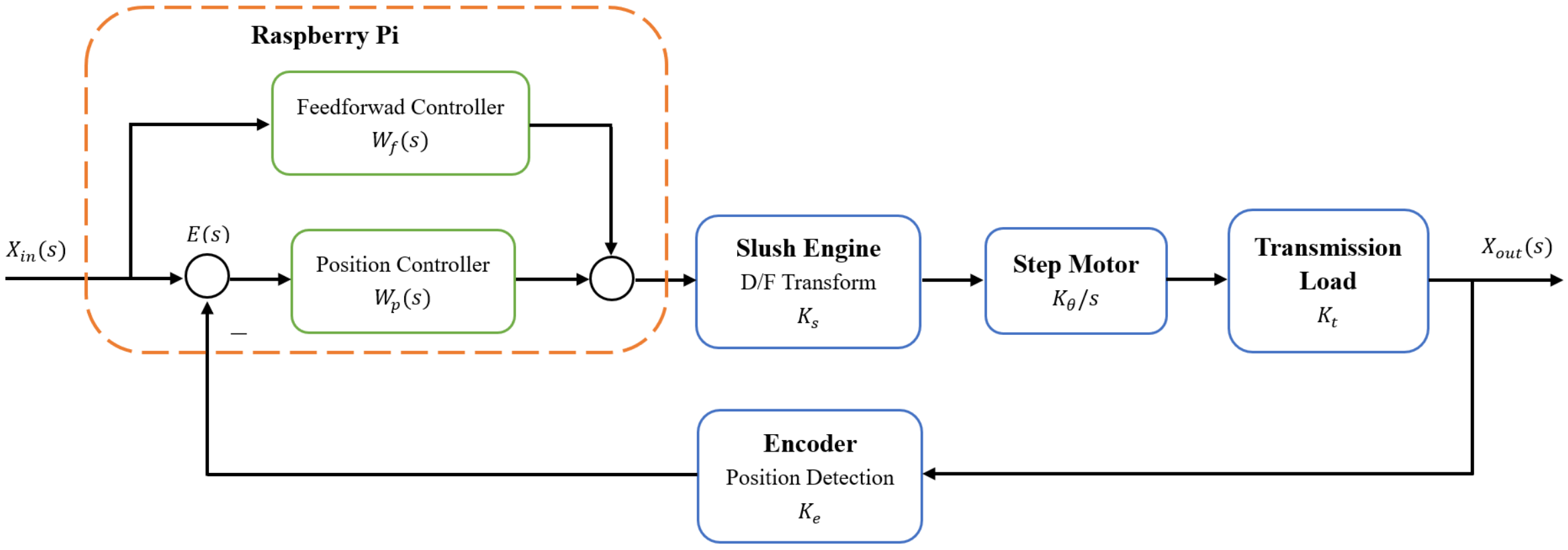

**Figure 14.** Close-loop control system of the step motor.

The step motor close-loop control system consists of five main parts: Raspberry Pi controllers, D/F transformation in Slush Engine, step motor, transmission load and motor encoder. Specifically, the D/F transformer in Slush Engine converts the digital signals from Raspberry Pi to the command pulses for the step motor, which can be idealized as proportional amplifier with $K_s$. The step motor under subdivision drive will integrate the input pulses into motor angles, and thus can be simplified as an integrator $K_\theta/s$. Ignoring the nonlinear factors, transmission loads of the step motor can be viewed as a proportion $K_t$. The feedback signal, detected by the encoder of each step motor, is a proportional measure of the real movement angle, with $K_e$ as the proportion. The feedforward controller and position controller are designed in the head file functions of this delta robot.

With the above close-loop control system, controllers $W_f(s)$ and $W_p(s)$ can be designed accordingly. The open-loop transfer function without feedforward controller can be formulated first.

$$G_{open}(s) = W_p(s)K_sK_\theta K_t/s, \tag{52}$$

For each time, the system input will be a step signal corresponding to a specific aim motion. In this case, we can form $X_{in}(s)$ as a unit step function with the following equation.

$$X_{in}(s) = 1/s, \tag{53}$$

The static error of this system can be calculated using Equations (52) and (53).

$$err = \lim_{s \to 0} \frac{sX_{in}(s)}{1+G_{open}(s)} = \lim_{s \to 0} \frac{1}{1+G_{open}(s)} = \frac{1}{1+K_{open}}, \tag{54}$$

$$K_{open} = \lim_{s \to 0} G_{open}(s), \tag{55}$$

In order to realize zero static error, $\lim\limits_{s \to 0} G_{open}(s)$ must be set as infinite, and thus the position controller should be chosen as a proportional controller as following.

$$W_p(s) = K_p, \tag{56}$$

With the position input $X_{in}(s)$ and position output $X_{out}(s)$, for convenience, the encoder gain can be simplified as $K_e = 1$. The close-loop transfer function with this position controller can be formulated as following.

$$G_{close}(s) = \frac{K_pK_sK_\theta K_t/s}{1+K_pK_sK_\theta K_t/s} = \frac{K_pK_sK_\theta K_t}{s+K_pK_sK_\theta K_t} = \frac{1}{Ts+1}, \tag{57}$$

$$T = 1/K_pK_sK_\theta K_t, \tag{58}$$

The $G_{close}(s)$ represents the relationship between $X_{in}$ and $X_{out}$, which should be set around 1 to realize good dynamic performance. In this case, T should be a small value, which means $K_p$ should be designed as large as possible. The real value of $K_p$ can be chosen during the experiment test for the unit step response.

In order to improve the dynamic performance without introducing big $K_p$, the feedforward controller was added to this system [19]. With another reason, the feedforward controller, which can be viewed as an open-loop controller, has the ability to cancel the external disturbance and noise, realize a faster recovery response. The close-loop transfer function and the error transfer function of the system with the feedforward controller can be deduced as following.

$$G_{close}(s) = \frac{K_p K_s K_\theta K_t + W_f(s) K_s K_\theta K_t}{s + K_p K_s K_\theta K_t}, \tag{59}$$

$$G_{error}(s) = \frac{s - W_f(s) K_s K_\theta K_t}{s + K_p K_s K_\theta K_t}, \tag{60}$$

The error transfer function of this system should be regulated as zero. In this case, the feedforward controller can be designed as a following.

$$W_f(s) = \frac{s}{K_s K_\theta K_t}, \tag{61}$$

With the above feedback control method, the step motor’s position can be precisely controlled with a faster dynamic response, as well as a better recovery performance under disturbance. The close-loop control of three upper arm step motors is realized in the function goTo( ), as shown in Table 4, integrating the functions of getPosition( ), run( ) and move( ). The experiment for testing step motor performance is delivered in Chapter 6.

## 5. Image Processing and Vision Servo System

Based on the programmable control method, a vision servo system is developed in python to perform the image processing [20] as well as constructing the whole workflow for picking-rotating-placing operations. In this system, a Raspberry Pi camera will serve as the target detector and the edge detection based on OpenCV will be used to detect the target's position as well as its angle.

### *5.1. Camera Calibration*

In order to reduce the image processing’s workload as well as improving efficiency, camera calibration [21] will be carried out to obtain appropriate target information. In this delta robot the camera calibration will mainly be used to constrain the detection area as well as establishing the coordinate system. The vision image before calibration is shown in Figure 15.

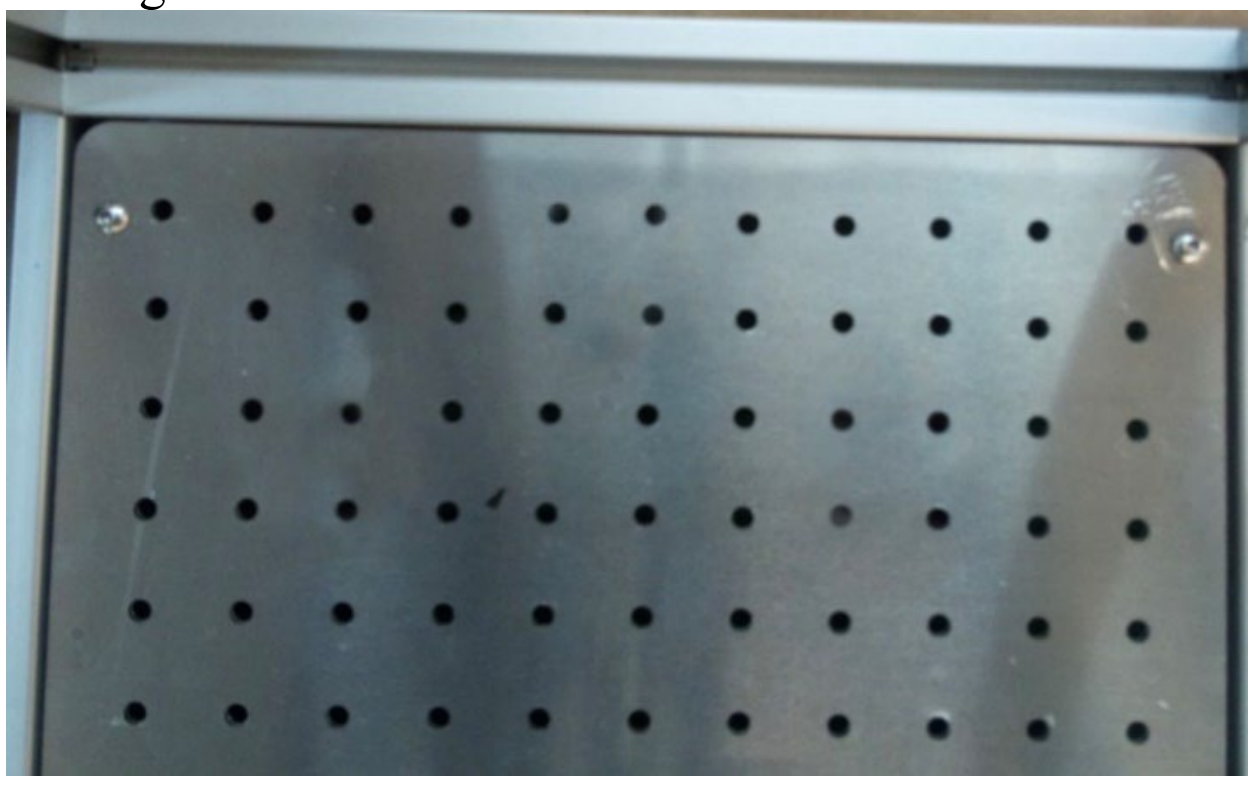

**Figure 15.** Camera vision before calibration.

Owing to the installing deviation, the original platform image cannot be directly used to detect the target, since the vision scope is overflowed and the vision frame is tilted with the real platform. In this case, ROI (Region of Interest) will be introduced to limit the detection area, and at the same time, image rotation will be used to correct the vision frame. The calibrated image after setting ROI and rotating is shown in Figure 16. The central bottom point $(x_o, y_o)$ will be chosen as the origin of coordinate system, as well as the x and y reference for delta robot dynamic control.

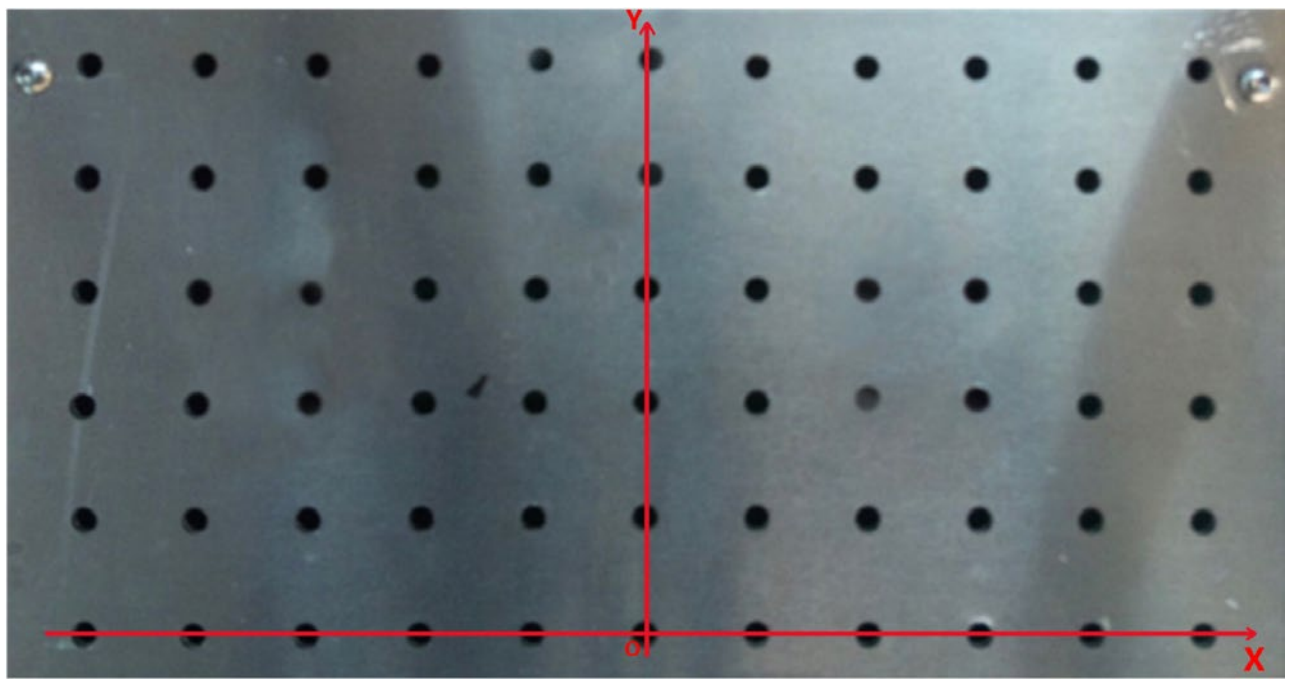

**Figure 16.** Camera vision after calibration.

### *5.2. Coordinate Mapping*

In order to obtain the target’s position and angle from the calibrated detection image, coordinate relationship between camera vision and real working platform should be determined. In this case, the black holes on the platform is designed for mapping the real distance in the working area to the pixel distance in the image. Using the color detection and Gaussian filter in OpenCV, as shown in the Figure 17, $6 \times 11$ black holes will be detected and their central pixel coordinates will also be known.

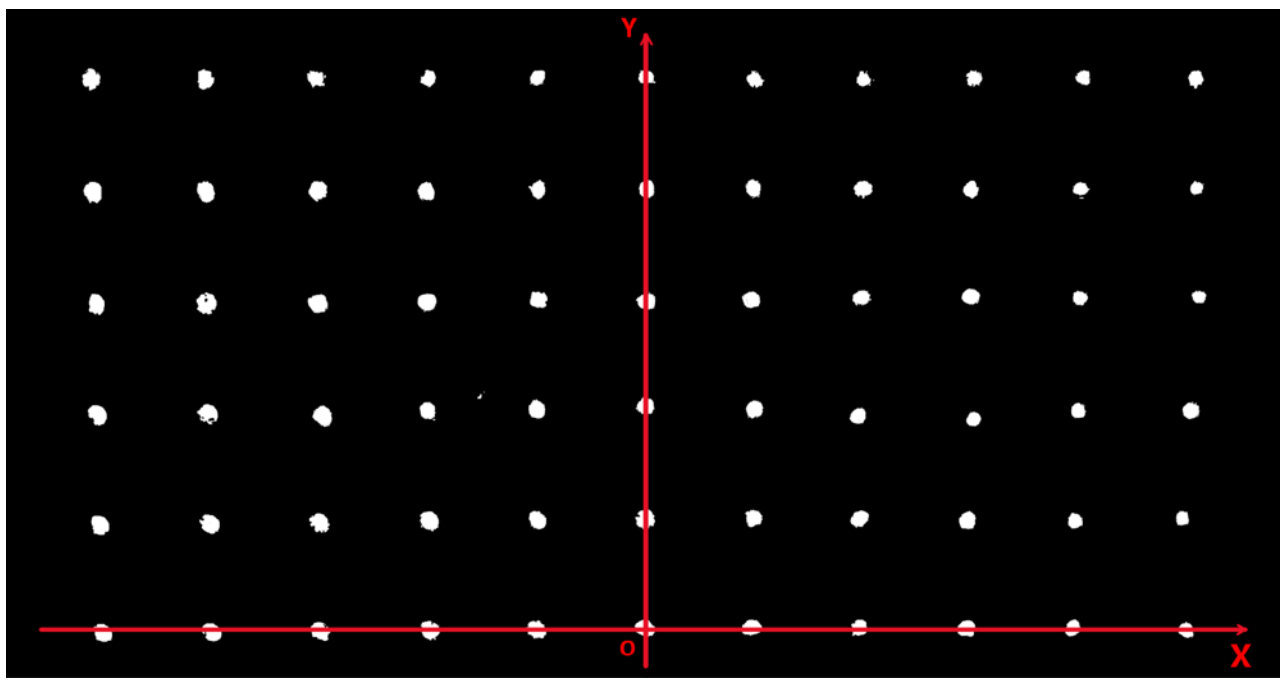

**Figure 17.** Black holes detection for coordinate mapping.

The black holes on the platform are designed to be spaced 2.5 cm apart, and thus construct a $6 \times 11$ real-hole-position: $(x_r, y_r)$. Together with the $6 \times 11$ pixel positions: $(x_p, y_p)$, obtained from the above black-hole-detection and after the data centralization around origin point, the relationship between the pixel position and real position: $x_p = \mathrm{f}(x_r, y_r)$ and $y_p = \mathrm{g}(x_r, y_r)$ can be approximated, which is shown in Figure 18. These two coordinate mappings can be used to calculate the real target position on the platform from its pixel position in the vision image, eliminating the mapping error caused by the camera’s visual angle with the platform.

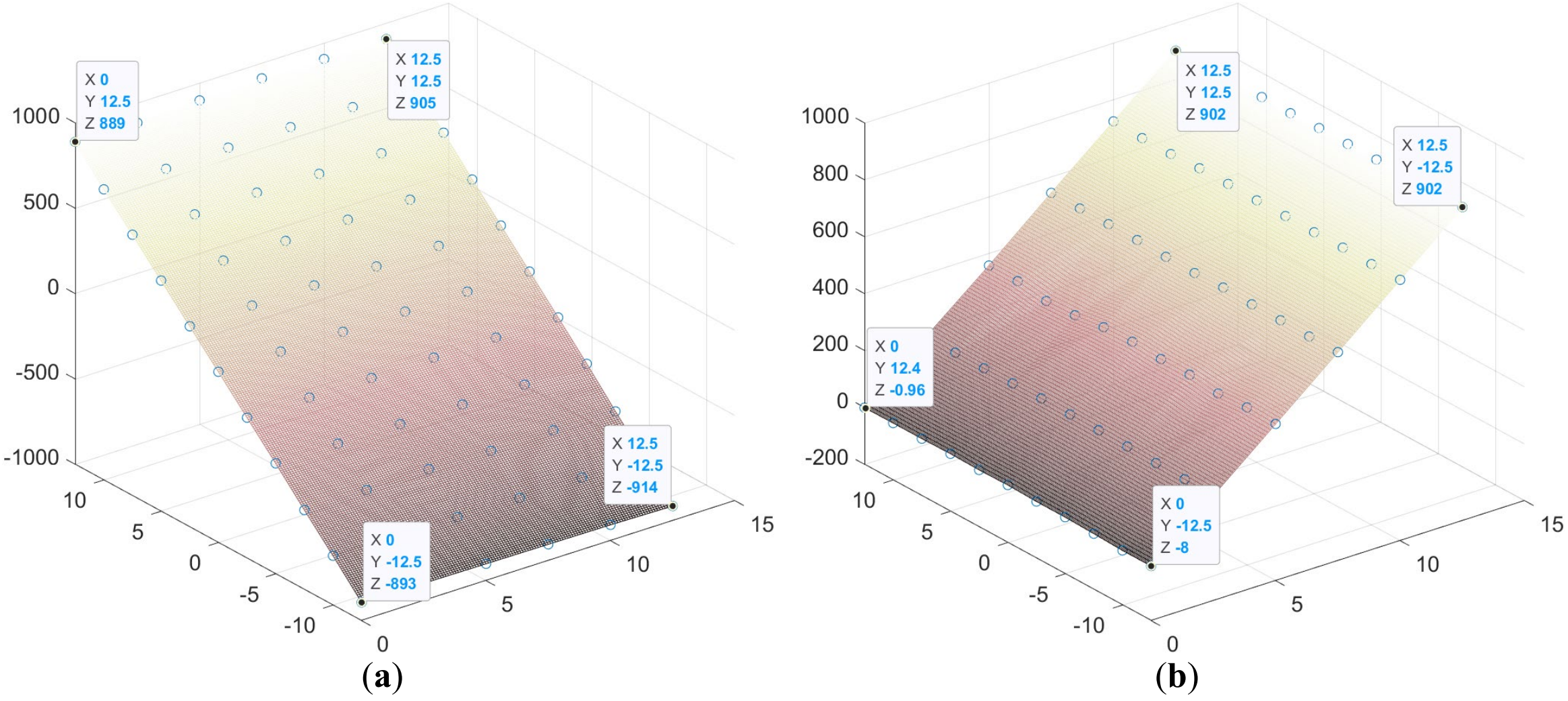

**Figure 18.** Relationship between pixel positions and real positions, (**a**) $x_p = \mathrm{f}(x_r, y_r)$; (**b**) $y_p = \mathrm{g}(x_r, y_r)$.

After the camera calibration and coordinate mapping processes, any point in vision image can be mapped to the real position on the platform, setting up a foundation for the following target position and angle detection.

## *5.3. Image Processing*

The image for target detection with coordinate system is shown in Figure 19, which contains the experimental targets that designed to be blocks with unit shape but different color. The image processing for this experiment can be extended to real-world targets with approximate rectangle shape and distinctive color from the platform background, such as the tablet packages, express boxes, electronic devices, etc. The whole image processing can be divided into two main parts: central position detection and angle detection.

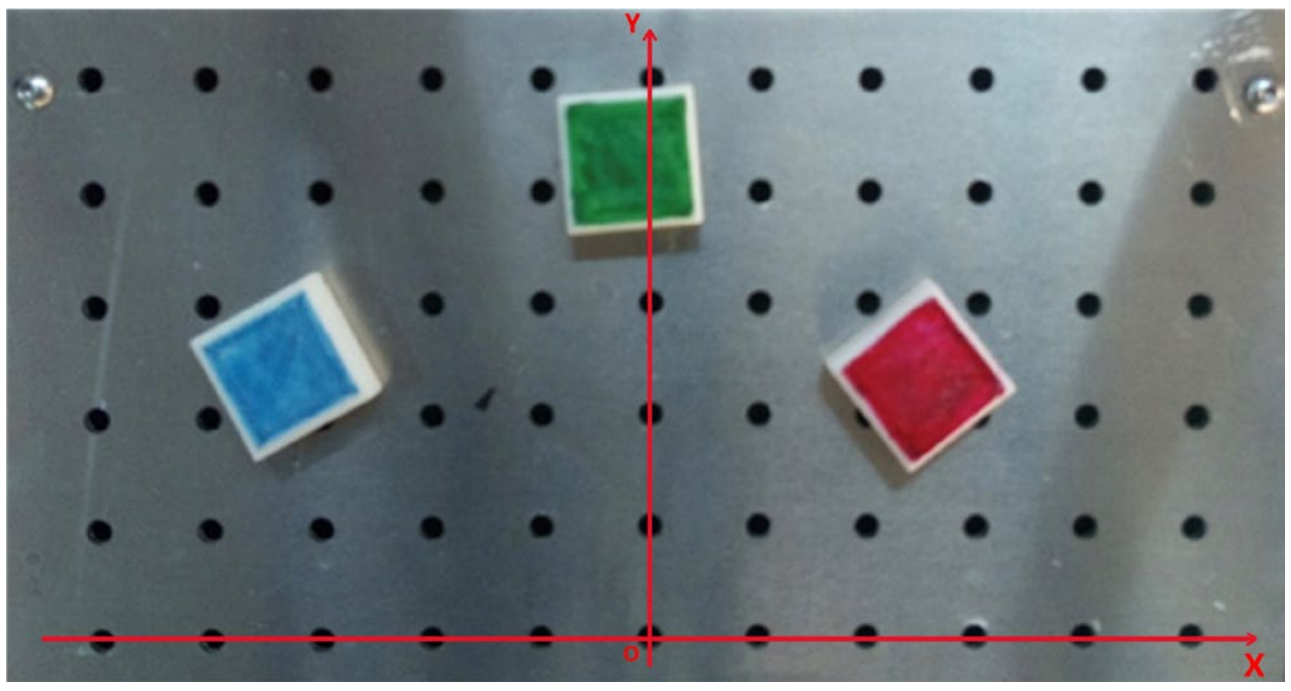

**Figure 19.** Calibrated image for target detection.

With the calibrated image, position detection will first extract targets from the background using the HSV color filter, and then calculate the number of targets as well as the corresponding central pixel positions. Next, coordinate relationship between image and real world: $x_p = \mathrm{f}(x_r, y_r)$ and $y_p = \mathrm{g}(x_r, y_r)$ will be used to obtain the real target position on the platform, with the origin $(x_o, y_o)$ as reference.

After detecting all the targets’ positions, ROI around these positions can be used to constrain the image range for angle detection, which should be able to contain the target with any posture. Then, using the Canny contour detection from OpenCV [22, 23], edges of each constrained image will be found and drawn in white color, as shown in Fig. 16. Filter can be used to eliminate noise edges and save the contour with specific shape and area, depending on different targets. Next, the minimum enclosed rectangle of each extracted contour will be found and drawn in green color, as shown in Figure 20. Four vertex positions of the rectangle will then go through the coordinate mapping and be used to calculate the target’s real angle with the reference.

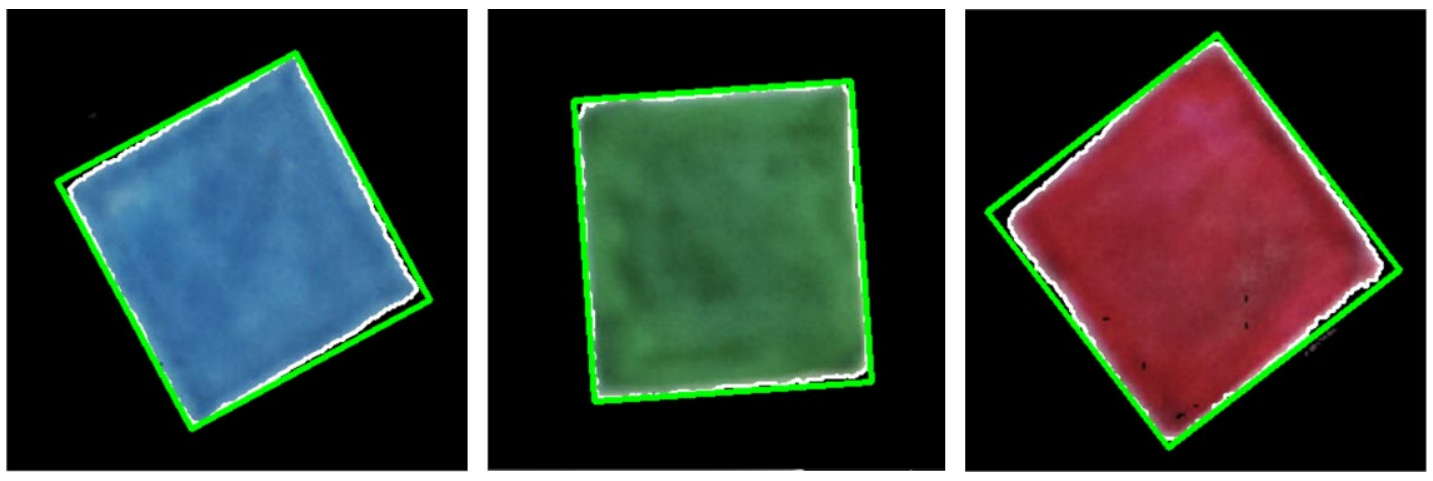

**Figure 20.** Target angle detection based on ROI.

## *5.4. Vision Servo System*

The real-time vision-servo system [24, 25, 26] for the picking-rotating-placing operations can be constructed using the above image processing, as well as the delta robot’s dynamic control system. As shown in Figure 21, the whole system has four main processes: system initial, image processing, dynamic control and system calibration.

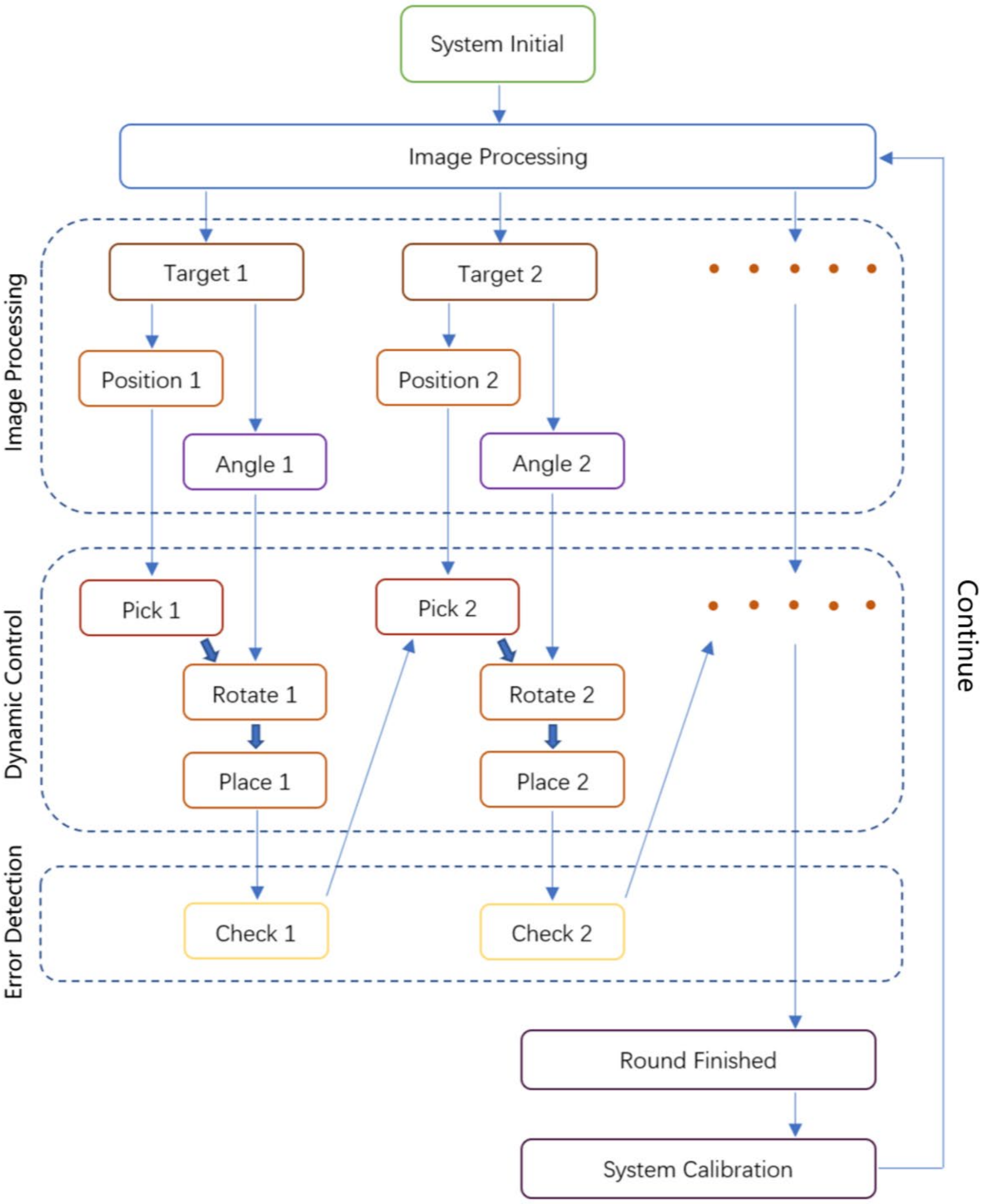

**Figure 21.** Delta robot vision servo system.

System initial includes camera initial and delta robot initial, which will calibrate end effector’s position as well as reporting any hardware error. The main body of the vision servo system is a detection-and-execution loop constructed by image processing and delta robot dynamic control. During each round (defined by each image processing), all of the target’s positions and angles will be detected and sent to the dynamic control system. After this, picking-rotating-placing operations will be executed and finished in a short time, owing to the fast response of delta robot. At the end of each loop, system calibration will be carried out to detect the deviation between end effector’s recorded position and the real position calculated from delta robot forward kinematics [27]. Besides, Deep neural networks could also be considered for intelligent system calibration [28-30].

### *5.5. Error Detection and Calibration*

After each picking-rotating-placing operation, error detection will be executed to test the mission completion. The check part includes the step motor position check, which will compare the encoder position and the recorded position, calibrate the deviation of the end effector position [31]. After this, another image capture and image processing specially for the target ROI will be processed to ensure the target was picked up and placed properly. The error detection and calibration work flow is shown in Figure 22.

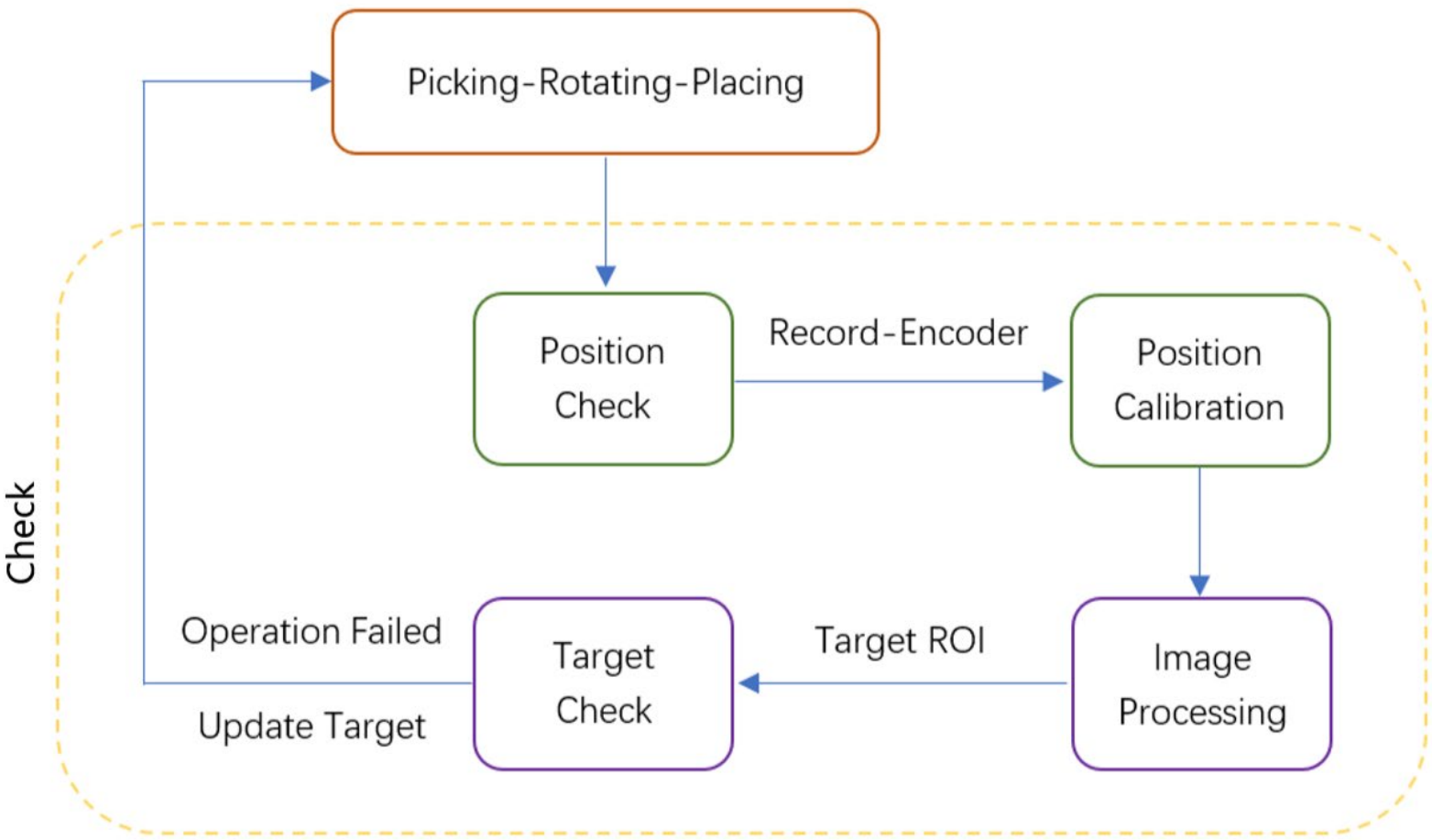

**Figure 22.** Error detection and calibration workflow.

## 6. Experiment Result and Analysis

Based on the above system design and control algorithms, experiments are conducted to validate the performance, including the tests for the close-loop step motor dynamic response, the picking-rotating-placing operation’s speed and accuracy, the operation range, and the maximum load.

### *6.1. Upper arm Step motor close-loop control test*

After designing, simulating and constructing the feedforward-feedback control system for the upper arm step motors discussed in Chapter 4.3, real experiments are carried out to verify the performance, as well as comparing the close-loop control with the open-loop control.

In the experiment, initialization of the upper arm is executed first to let it reach the corresponding limit switch and set the current position as zero, using the goUntilPress and setAsHome functions shown in Table 4. After this, a step signal with the value of 60 is sent to the step motor to let it turn $60^0$ with the transmission load. The angle data during the experiment is recorded for each 0.01 second. The close-loop control and open-loop control are tested respectively, as shown in Figure 23.

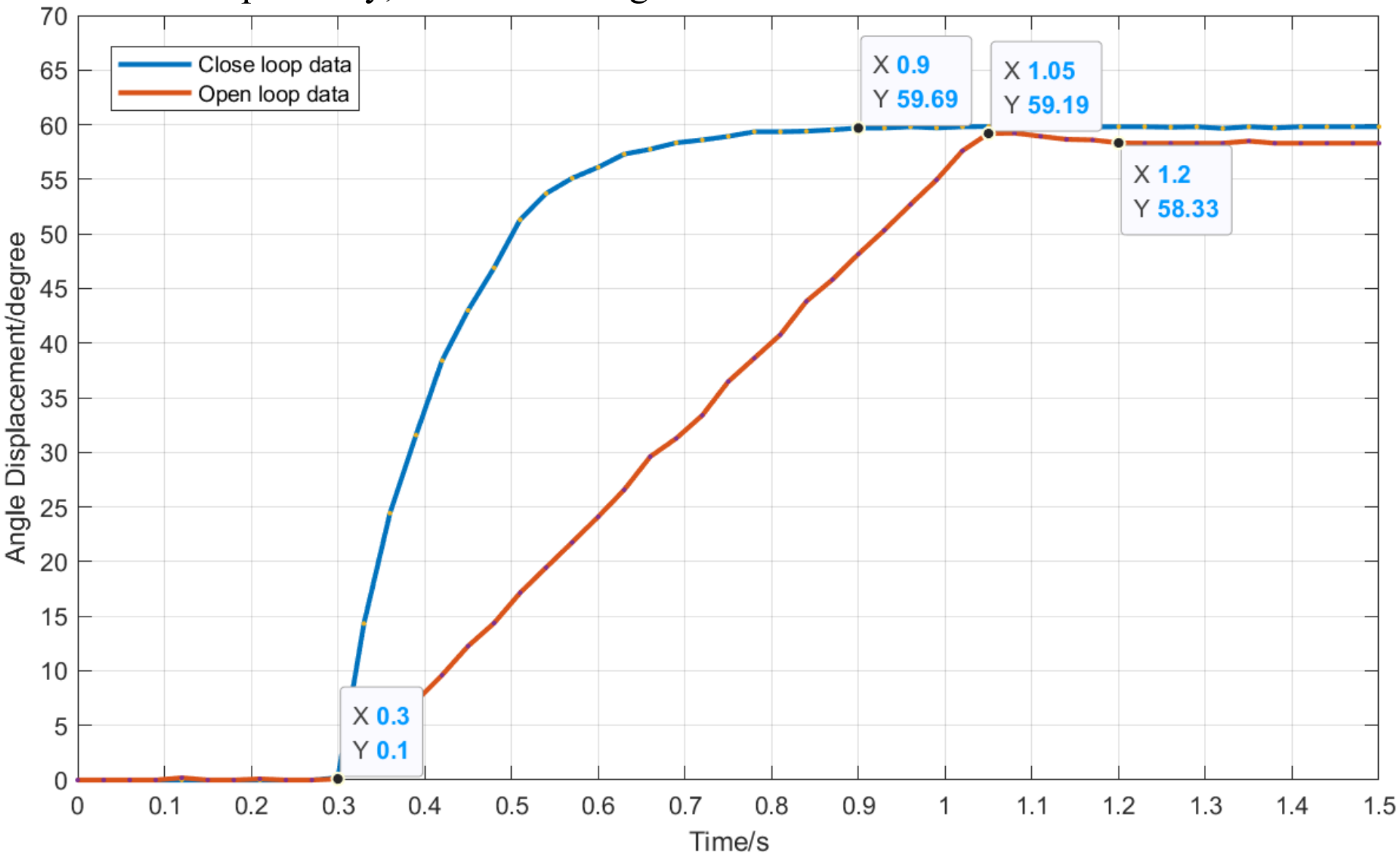

**Figure 23.** Step motor response with the close-loop control and open-loop control method.

According to the experiment data shown above, under the transmission load, the final stable value of the angular displacement for the open-loop control is $58.33^0$, but for the close-loop control is $59.69^0$. The stable time for the open-loop control is 0.9s, but for the close-loop control is 0.6s. Besides, an overshoot is detected in the open-loop control system with the value as $59.19^0$.

In conclusion, the close-loop control method for the step motor can constrain the angle error of the upper arm within $0.4^0$, which corresponding to 1 ~ 2mm error in the end effector position. The dynamic response of the upper arm is also improved from $66.7^0/s$ to $100^0/s$. With close-loop control, the overshoot and vibration of the step motor can also be reduced.

## *6.2. Picking-Rotating-Placing Performance test*

After constructing the whole 4-DOF delta robot vision-servo system, three groups of experiments for testing the vision-based picking-rotating-placing operations are designed. The target number for these three groups is set as two, four and six respectively, and the targets’ positions and angles are randomly laid. In each group, the sorting experiment with its corresponding target mission will be carried out for ten times to reduce the random error and get the average performance.

In each experiment, the total sorting operation time, as well as the total time for image processing, which includes the overhead image processing and check image processing, as show in Chapter 5.4 and Chapter 5.5, will be recorded. The experiment results are shown in Figure 24-29 respectively.

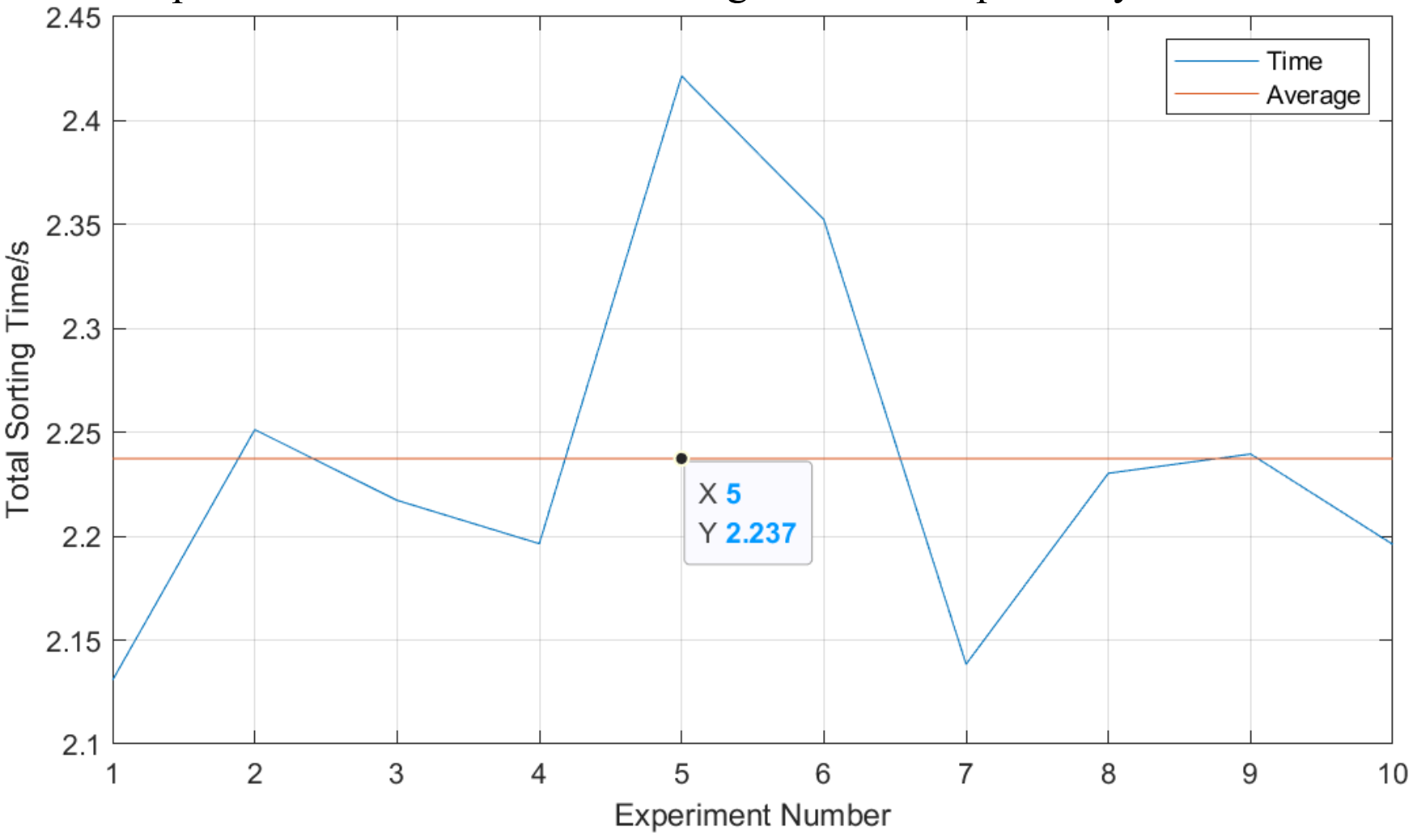

**Figure 24.** Total sorting time for two targets mission.

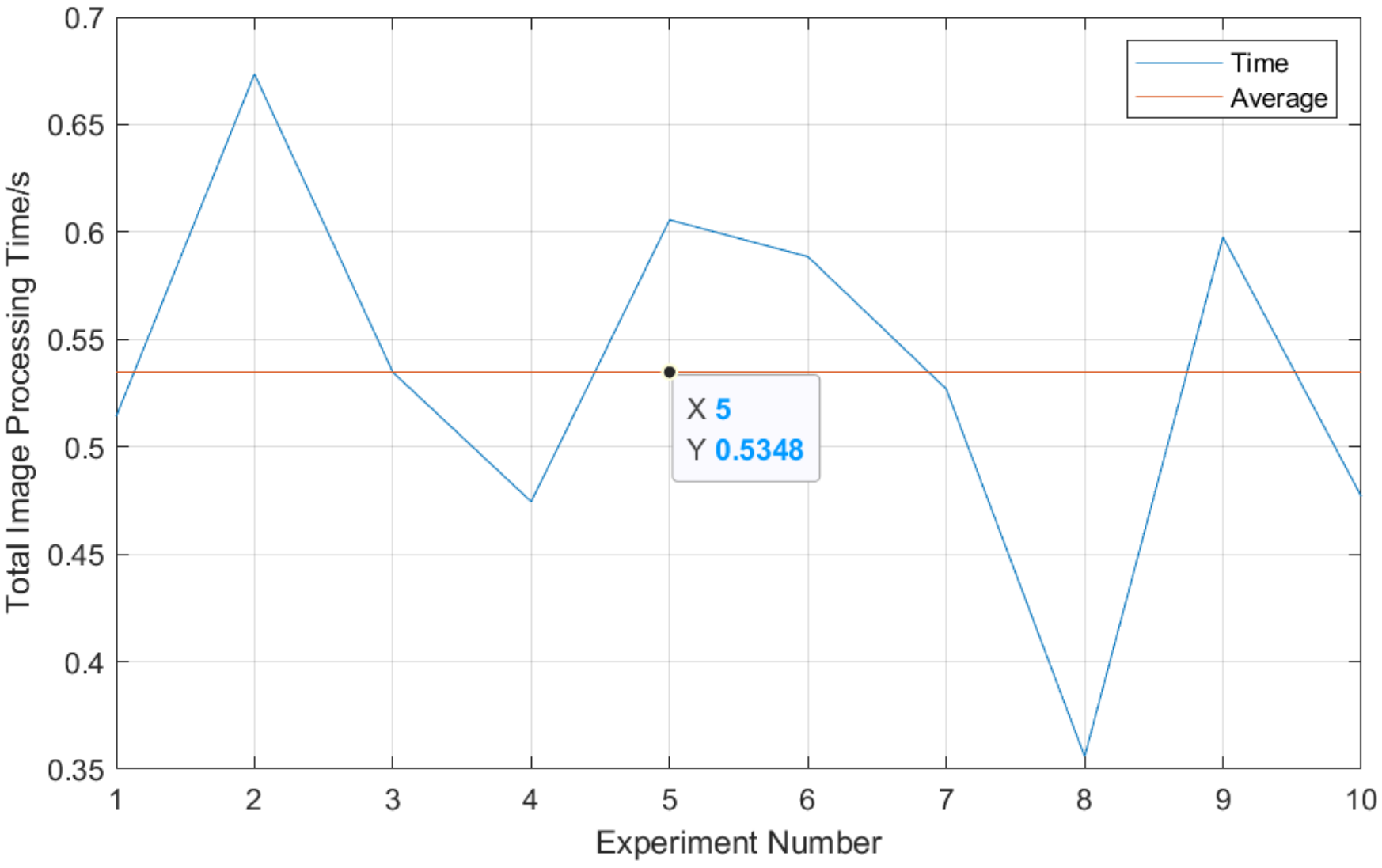

**Figure 25.** Total image processing time for two targets mission.

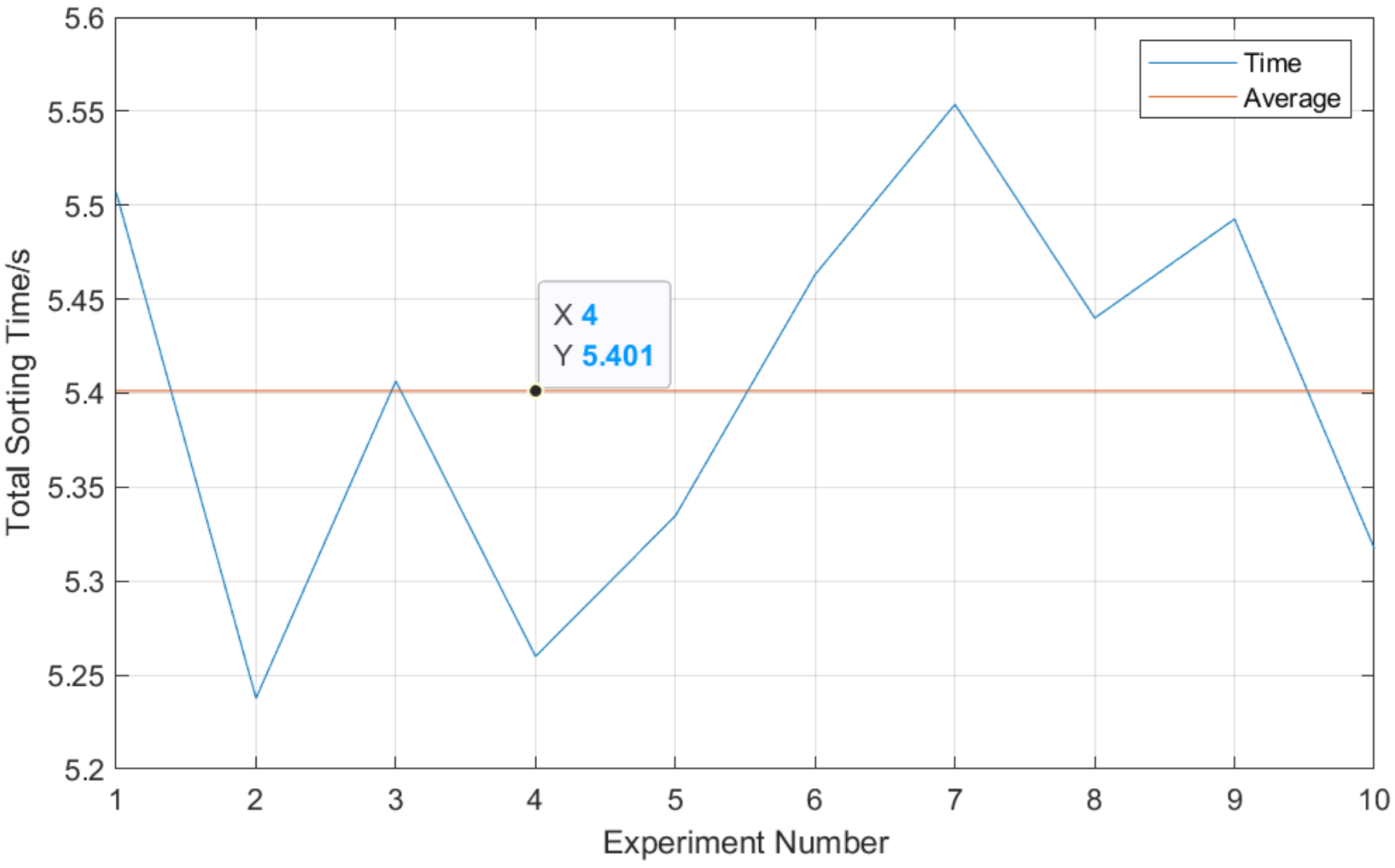

**Figure 26.** Total sorting time for four targets mission.

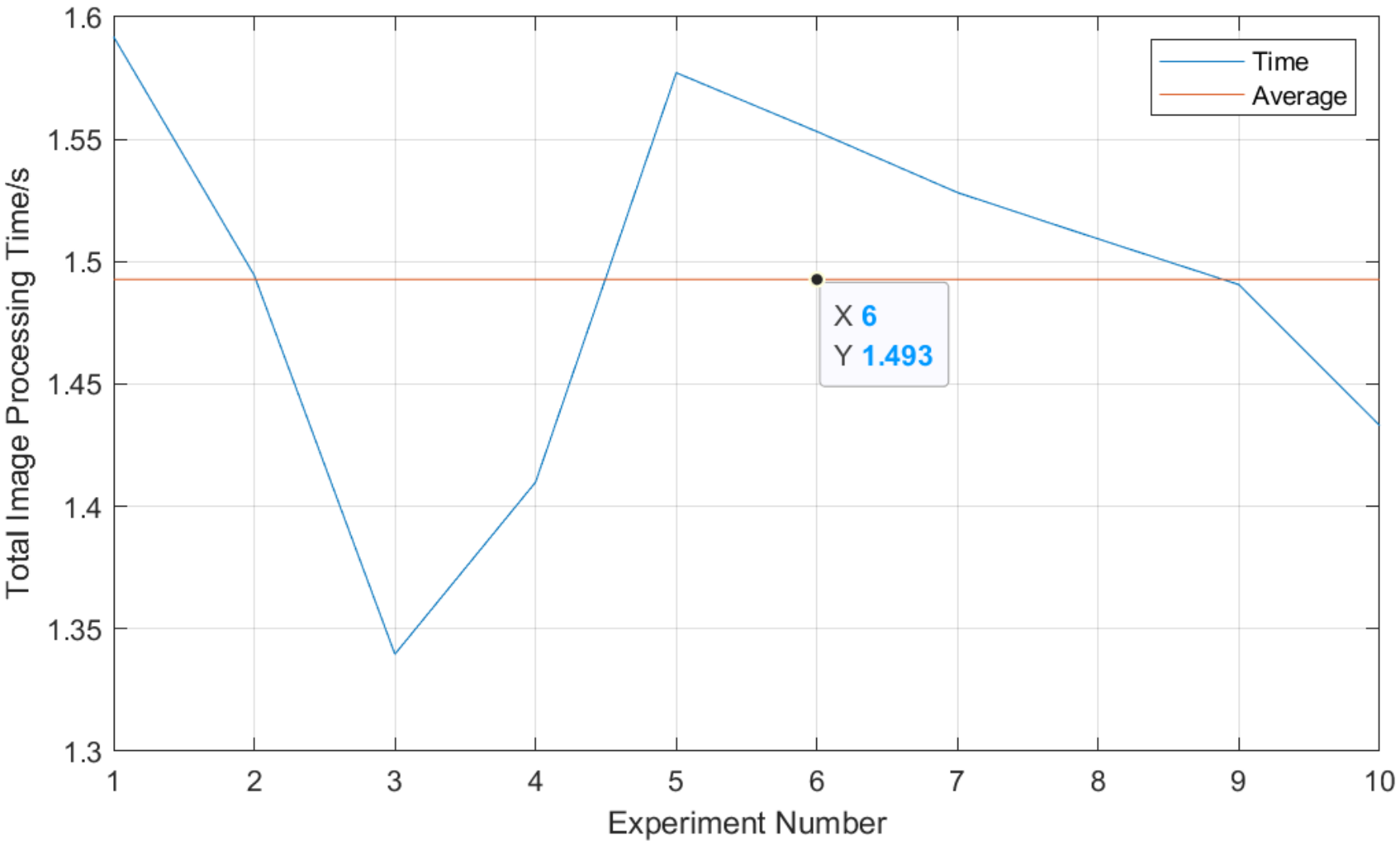

**Figure 27.** Total image processing time for four targets mission.

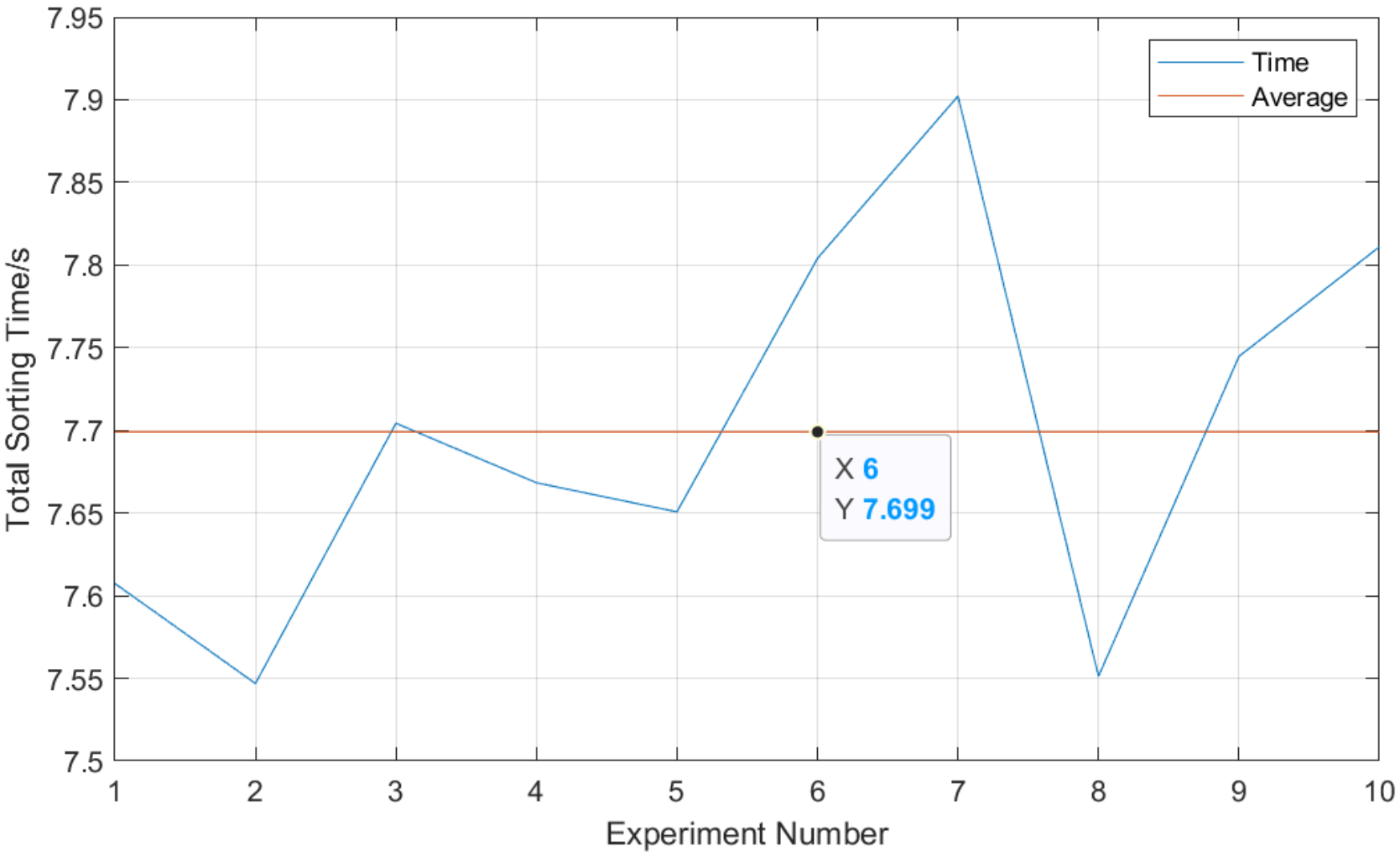

**Figure 28.** Total sorting time for six targets mission.

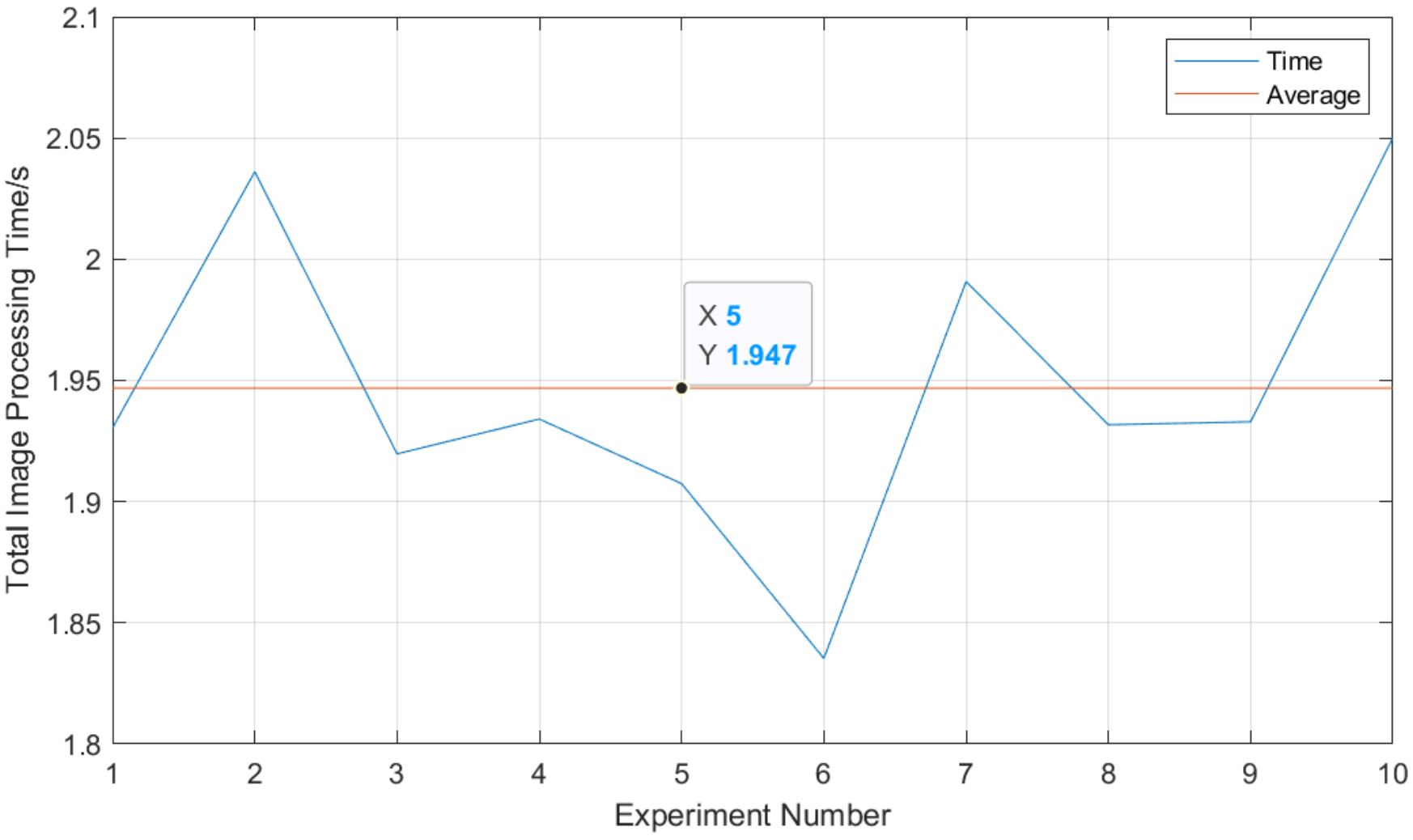

**Figure 29.** Total image processing time for six targets mission.

The above experiments for two, four and six targets’ sorting can be used to determine the average sorting period, the average image processing time and the average dynamic motion time for each target. During these experiments, the working area, maximum load and the end position error can also be tested. The summary for the 4-DOF delta robot performance is shown in Table 6.

**Table 6.** The performance of the 4-DOF 3D-printed delta robot.

| Performance | Value |
| --- | --- |
| Average sorting period | 1.3 s/each |
| Average image processing time | 0.3 s /each |
| Average dynamic motion time | 1.0 s /each |
| Operation height range | -200 ~ -290 mm |
| Operation max-radius | 90 ~ 130 mm |
| Repeat location error | $\pm 4$ mm |
| Maximum load | 150 g |

In these experiments, the end effector follows the command signals accordingly, which demonstrates stable performance of the delta robot system as well as its detecting-picking-rotating-placing-checking loop. Compared with the high-cost delta robot, this 3D-printed delta robot can reduce cost while maintaining good dynamic performance, with the average 4-DOF sorting period as 1.3 s. The repeat location error of the end effector can be controlled within 4 mm, under the feedback control of the upper arm step motors. The operation range of this delta robot can be easily modified by redesigning the dimensions shown in Table 1. And the end effector can also be adjusted easily according to different target size and weight. Overall, this 4-DOF 3D-printed delta robot offers a realistic choice for the picking-rotating-placing operations.

## 7. Educational Application: Robot Construction as a Teaching Platform

The robot can be used as a build-to-learn platform in which learners work from component design through an operational automated system. The 3D-printed structure allows students to revise arm geometry, joint features, and end-effector fixtures, manufacture replacement components, and investigate how design decisions affect assembly, stiffness, mass, workspace, and positioning performance. This emphasis on making and testing distinguishes the platform from conventional exercises limited to commanding a complete robot.

### *7.1. Proposed scaffolded learning activities*

We proposed the following activities as the main learning channels of our proposed low-cost robot:

- Module 1 — Mechanical design and additive manufacturing: inspect CAD models, select printing parameters and materials, fabricate arms and joints, assemble the mechanism, and document dimensional deviations and fit. Learning evidence may include CAD revisions, printed components, assembly records, and design justifications.

- Module 2 — Robot kinematics and workspace: derive or implement inverse and forward kinematics, compare calculated positions, identify reachable and safe regions, and test the influence of arm lengths. Learning evidence may include calculation notebooks, simulated workspaces, and measured-versus-predicted position plots.
- Module 3 — Actuation, sensing, and control: wire stepper motors, encoders, and limit switches; implement homing and safe movement; compare open-loop and feedback-assisted motion; and characterize transient response. Learning evidence may include control diagrams, source code, and response plots.
- Module 4 — Machine vision and calibration: calibrate the camera, establish pixel-to-world coordinate mapping, detect targets, estimate orientation, and quantify detection errors under varying conditions. Learning evidence may include calibration datasets and detection-accuracy results.
- Module 5 — Integrated automation challenge: combine detection, inverse kinematics, motion execution, end-effector rotation, pick-and-place, and verification in a working cycle. Teams can diagnose errors at the mechanical, electrical, software, and sensing interfaces and report cycle time, successful placements, and repeatability.

### *7.2. Suggested instructional and assessment model*

A staged implementation could begin with instructor-supplied CAD and baseline code, followed by student modification of individual subsystems and, finally, team-based integration. Suggested assessment dimensions are design rationale, manufacturability, functional integration, safe operation, troubleshooting quality, technical communication, and measured system performance. A pre/post concept assessment, student artifacts, observation rubrics, and structured feedback could be used to investigate learning outcomes; no such educational assessment is claimed in the present study.

### *7.3. Accessibility, reproducibility, and limitations*

The reported $800–$1,000 manufacturing cost should be supported by a bill of materials that identifies currency, component prices, printing material, machine time, electronics, assembly labour, and exclusions. The manuscript notes that some structural components were produced using metal additive manufacturing followed by machining; therefore, the robot should not be described as entirely FDM-printed or readily reproducible with only a desktop printer. A teaching-oriented release would ideally include CAD files, printing settings, assembly instructions, wiring diagrams, software versions, calibration procedures, safety precautions, and maintenance guidance. Comparative affordability and educational effectiveness should be evaluated rather than assumed.

### *7.4. Future educational evaluation*

Future deployments should evaluate the platform in actual courses or Learning Factory activities. Possible measures include student ability to connect kinematic models with physical behaviour, competence in system integration and fault diagnosis, completion time for practical tasks, and reliability across repeated student builds. These investigations would establish whether the proposed platform improves learning compared with conventional laboratory arrangements.

## 8. Conclusions

In this paper, a low-cost 4-DOF 3D-printed delta robot is proposed for fast vision-based picking-rotating-placing operations. The main body of that delta robot is made of light 3D-printed materials which enables fast execution and response. The fourth degree of freedom is realized by attaching a fourth light step motor on the moving platform, which can rotate end effector without destroying the dynamic performance. Moreover, the self-designed motor driver: “Slush Engine”, together with the raspberry Pi, sets up a programmable control system with open-sourced head files in Python, making this delta robot much more controllable. Using the control functions of this system, step motors’ simultaneously control, as well as the feedforward-feedback control algorithm can be easily implemented. The target’s position and angle detection can be realized based on OpenCV-Python. A vision-servo system is finally developed to combine the image processing, dynamic control and error calibration together. In the end, experiments are conducted accordingly, which demonstrate realistic dynamic performance of the delta robot system. This work contributes to the growing body of research on parallel robots with fewer degrees of freedom [32, 33].

In summary, the outstanding features of this delta robot are listed as following.

1. Low-cost: Compared with the existing high-cost delta robots, this 3D-printed delta robot can reduce the manufacturing cost while maintaining good sorting performance.
2. 4-DOF with less inertial: The 3D-printed light-weight moving parts of this delta robot can compensate the additional inertial introduced by the fourth step motor on the platform.
3. 3D-printed: In addition to reducing inertial and cost, the 3D-printed parts can be redesigned and produced easily, which makes this delta robot appropriate for further development.
4. Programmable system with open-sourced control functions: Well defined functions are provided for the users to construct their own systems, which will make this robot the best choice for the researchers and educators.
5. Step motor simultaneously control: Using the self-designed control driver, four step motors can be controlled simultaneously, which can increase the picking-rotating-placing speed.
6. Step motor feedforward-feedback control: Using the open-sourced control library, close-loop control of the step motors can be easily realized based on the controller design.
7. Vision-servo system: The potential applications of this delta robot are further expanded by introducing the vision-servo system, which integrates the image processing, dynamic control and error calibration parts together.

In conclusion, the low-cost 3D-printed structure of this 4-DOF delta robot, together with the programmable vision servo system, offers great developing prospects for target’s picking-rotating-placing operations to enrich the project-based learning opportunities [34-39]. From an educational perspective, the prototype also provides a foundation for a build-to-learn robotics platform: students can manufacture and modify components, implement kinematic and control algorithms, integrate sensing and actuation, and validate an end-to-end automation task. This pedagogical use is proposed rather than experimentally demonstrated in the present manuscript; future work should document classroom deployment, reproducibility, safety, and learning outcomes.

**Funding:** This research was funded by MITACS under Grant 18171, Canada.